\documentclass[conference]{IEEEtran}

\usepackage[utf8]{inputenc} 
\usepackage[T1]{fontenc}  
\usepackage{mathrsfs}
\usepackage{%
algorithm,%
algpseudocode,%
amsfonts,%
amsmath,%
amssymb,%
amsthm,%
bbm,%
caption,%
cite,%
comment,%
extarrows,%
epstopdf,%
etoolbox,%
float,%
graphicx,%
hyperref,%
indentfirst,%
listings,%
mathtools,%
nccmath,%
paralist,%
pgfplots,%
subcaption,%
tikz,%
todonotes,%
url,%
xcolor,%
xspace
}

\pgfplotsset{plot coordinates/math parser=false}
\usepgflibrary{%
patterns,%
}

\usetikzlibrary{%
arrows,%
automata,%
chains,%
decorations.pathreplacing,%
intersections,%
positioning,%
shapes,%
}

\IEEEoverridecommandlockouts

\theoremstyle{definition}

\theoremstyle{remark}

\definecolor{darkgreen}{rgb}{0.0, 0.5, 0.0}

\newcommand{\set}[1]{\left\lbrace#1\right\rbrace}

\newcommand{\E}{\mathbb{E}}
\newcommand{\N}{\mathbb{N}}
\newcommand{\R}{\mathbb{R}}

\newcommand{\cB}{\mathcal{B}}

\newcommand{\cD}{\mathcal{D}}

\newcommand{\cG}{\mathcal{G}}

\newcommand{\cN}{\mathcal{N}}

\newcommand{\cV}{\mathcal{V}}

\newcommand{\cZ}{\mathcal{Z}}

\renewcommand{\ge}{\geqslant}
\renewcommand{\le}{\leqslant}

\newcommand{\iid}{\emph{i.i.d.}}
\newcommand{\ER}{\text{Erd\H{o}s--R\'enyi}\xspace }

\usepackage{xcolor}
\usepackage{xcolor}

\title{\LARGE{Create, Duplicate, or Be Eaten: Random-Walk Learning vs. the Pac-Man Attack}}

\author{
Xingran Chen, Parimal Parag, and Salim El Rouayheb
\IEEEcompsocitemizethanks 	 
{
\IEEEcompsocthanksitem  Xingran Chen, Engineering Systems and Design Pillar, Singapore University of Technology and Design, Singapore (chen\_xingran@sutd.edu.sg).
\IEEEcompsocthanksitem  Parimal Parag, Department of Electrical Communication Engineering, Indian Institute of Science, Bengaluru, India (parimal@iisc.ac.in).
\IEEEcompsocthanksitem  Salim El Rouayheb, Department of Electrical and Computer Engineering, Rutgers University, Piscataway, NJ, USA (salim.elrouayheb@rutgers.edu).
}
\IEEEcompsocitemizethanks{
This work was supported in part by the National Science Foundation of China (62401111), the Scheme for Promotion of Academic and Research Collaboration (SPARC/2025-2026/P4239), Qualcomm Inc. through Qualcomm University Relations 6G India, the Anusandhan National Research Foundation (CRG/2023/008854), the Centre for Networked Intelligence at IISc (a Cisco Corporate Social Responsibility initiative), and the Army Research Lab (W911NF-24-2-0172).
}
\IEEEcompsocitemizethanks{This work has been accepted for publication at the 60th Annual Asilomar Conference on Signals, Systems, and Computers (Asilomar 2026).}
}

\begin{document}

\maketitle

\begin{abstract}
Random-walk learning offers a communication-efficient approach
to decentralized training, but it is vulnerable to the
Pac-Man attack, in which a malicious node silently terminates
visiting walks and can eventually halt learning
\cite{AC,chen2026selfcreating}. The challenge is to replenish
lost walks using only local information while controlling
communication overhead. Recently, two   algorithms were proposed to address
this challenge through local visit timing.
\textsc{Duplicate-if-Late} (\textsc{DIL}) \cite{AC} allows a
node to duplicate an arriving walk when the time since its
previous visit exceeds a threshold.
By duplicating live walks, \textsc{DIL}
preserves their accumulated learning progress, but it cannot
recover once all walks disappear.
\textsc{Create-if-Late} (\textsc{CIL})
\cite{chen2026selfcreating} addresses this limitation by
allowing a node to launch a new walk from a locally saved
model after prolonged inactivity. However, waiting for
creation and restarting from a stale model can slow learning.
These complementary strengths motivate
\emph{Duplication and Creation} (\textsc{DuC}), a decentralized
hybrid that uses \textsc{DIL} to sustain learning from active
models and \textsc{CIL} to enable recovery after extinction.
We study how the two thresholds trade off model staleness
and communication overhead. Our numerical experiments show  that \textsc{DuC} achieves comparable
learning performance to small-threshold \textsc{DIL} and
\textsc{CIL} in similar time, with less cumulative communication.
\end{abstract}


\section{Introduction}
Learning at scale poses a coordination challenge when training data are spread across many devices or organizations \cite{chen2021communication}. A common approach is to have a central server collect local updates and distribute the aggregated model \cite{pmlr-v54-mcmahan17a}. The server can become a communication bottleneck and a single point of failure for the entire training process \cite{wittkopp2021decentralized}. Decentralized learning shifts the responsibility for coordinating training from a central server to the nodes themselves, which communicate directly with their neighbors \cite{lian2017decentralized}. 

Random-walk learning, also known as token-based algorithms \cite{10.5555/3618408.3618786}, provides an efficient and scalable mechanism for decentralized learning. A model-carrying token traverses the communication graph, and each visited node updates the model using its local data. Each step requires computation at one node and, when the token moves, a model transfer over one link. To avoid confusion with tokens in large language models, we use the terms \textit{token and walker interchangeably} throughout this paper. In typical consensus- and gossip-based algorithms, nodes maintain separate models and repeatedly exchange and combine them with their neighbors \cite{lian2017decentralized}. Updating a model as it travels through the network avoids these repeated exchanges and aggregations of separate model copies, which can substantially reduce communication and computation overhead \cite{ayache2021private, gholami2026tale}. These savings make random-walk learning particularly attractive as decentralized learning systems grow.

\begin{figure}[t!]
 \centering
\includegraphics[width=0.35\textwidth]{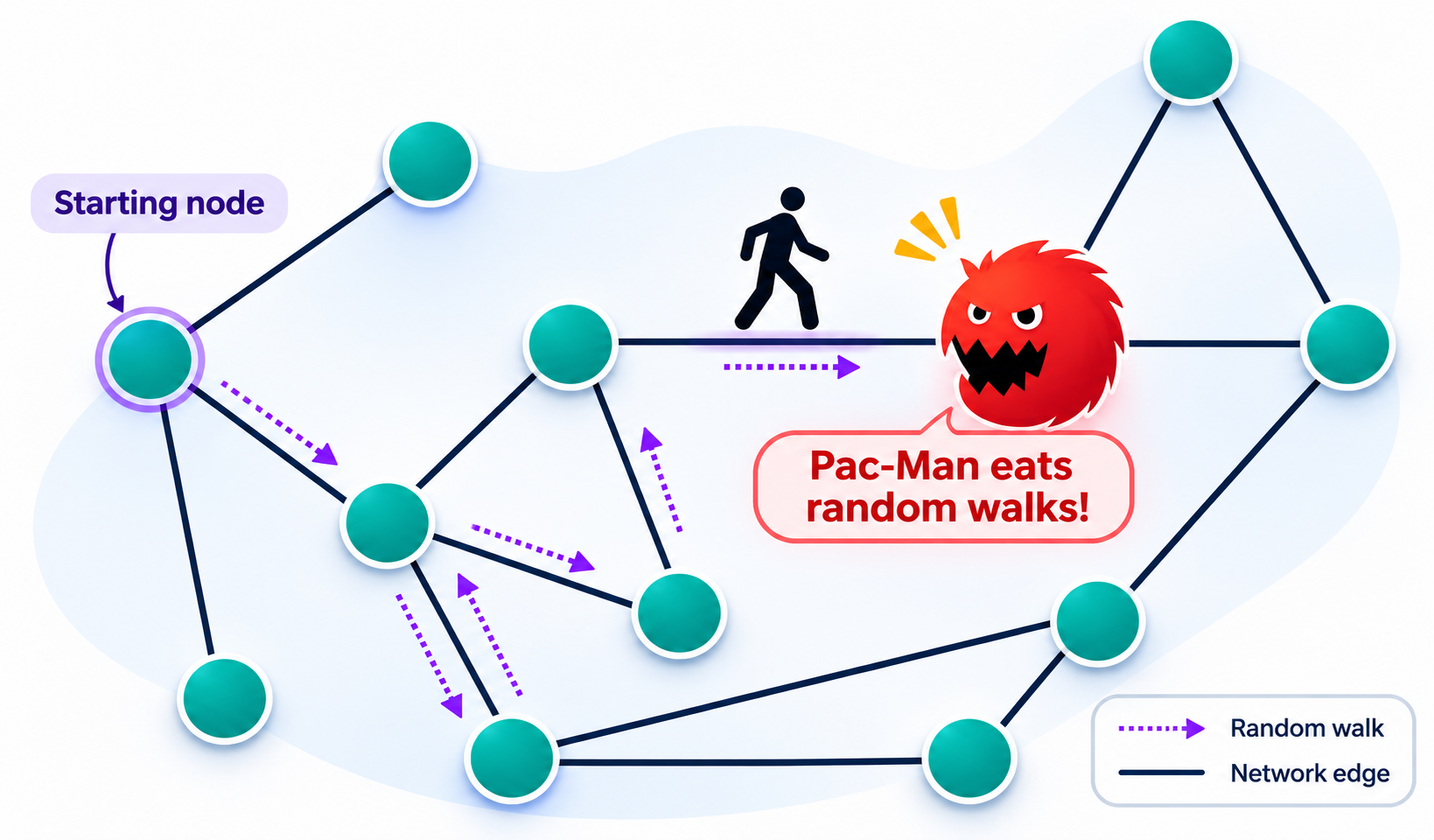}
\vspace{2mm}
\caption{Pac-Man attack \cite{chen2026selfcreating}: A malicious node (shown in red) intercepts and  terminates any visiting random walk (RW) with a positive probability $\zeta$. Despite behaving like a benign node to its neighbors, it prevents the RW from continuing, leading to eventual extinction of all walks in the network.}
\label{fig:PacMan}
\end{figure}

This reliance on walker movement also exposes random-walk learning to failures and security threats \cite{10693599, 9714881}. Conventional defenses against poisoning and Byzantine behavior often focus on detecting or mitigating corrupted updates \cite{10633251, selfdup}. In random-walk learning, however, a malicious node can compute a valid local update and still disrupt training by silently terminating the token that carries the model. We call this the \textit{Pac-Man} attack \cite{AC, chen2026selfcreating} (see Fig.~\ref{fig:PacMan}). Because the node can appear to behave normally under standard fault-tolerance mechanisms, such as retransmission, replication, and timeout-based recovery \cite{schneider1990implementing, lamport1998part, lamport1982byzantine, elnozahy2002survey, chandra1996unreliable, 10.5555/320673}, it can be difficult to detect or isolate. Even when learning starts with multiple redundant walks, a single Pac-Man node can gradually eliminate the entire population without triggering an explicit alarm. Once no active walker remains, learning stops.

In \cite{selfdup, egger2024self}, the authors propose \textsc{DeCaFork} to recover from sudden failures that eliminate many random walks at once. Under a Pac-Man attack, the population can decline gradually as walks are terminated upon visiting a malicious node. The challenge is to prevent the walkers from dying out while keeping their population under control. Each node can act only on what it observes locally, and there is no central controller that tracks how many walks are still active. The key observation is that  visits to a node tend to become less frequent as the number of active walkers in the network falls. A node can therefore use the time since its last visit as a local signal of possible walker loss. We use this signal in the following two mechanisms for sustaining learning under a Pac-Man attack.

\begin{figure}[!t]
\centering
\begin{minipage}[t]{0.48\linewidth}
\centering
\includegraphics[width=\linewidth]{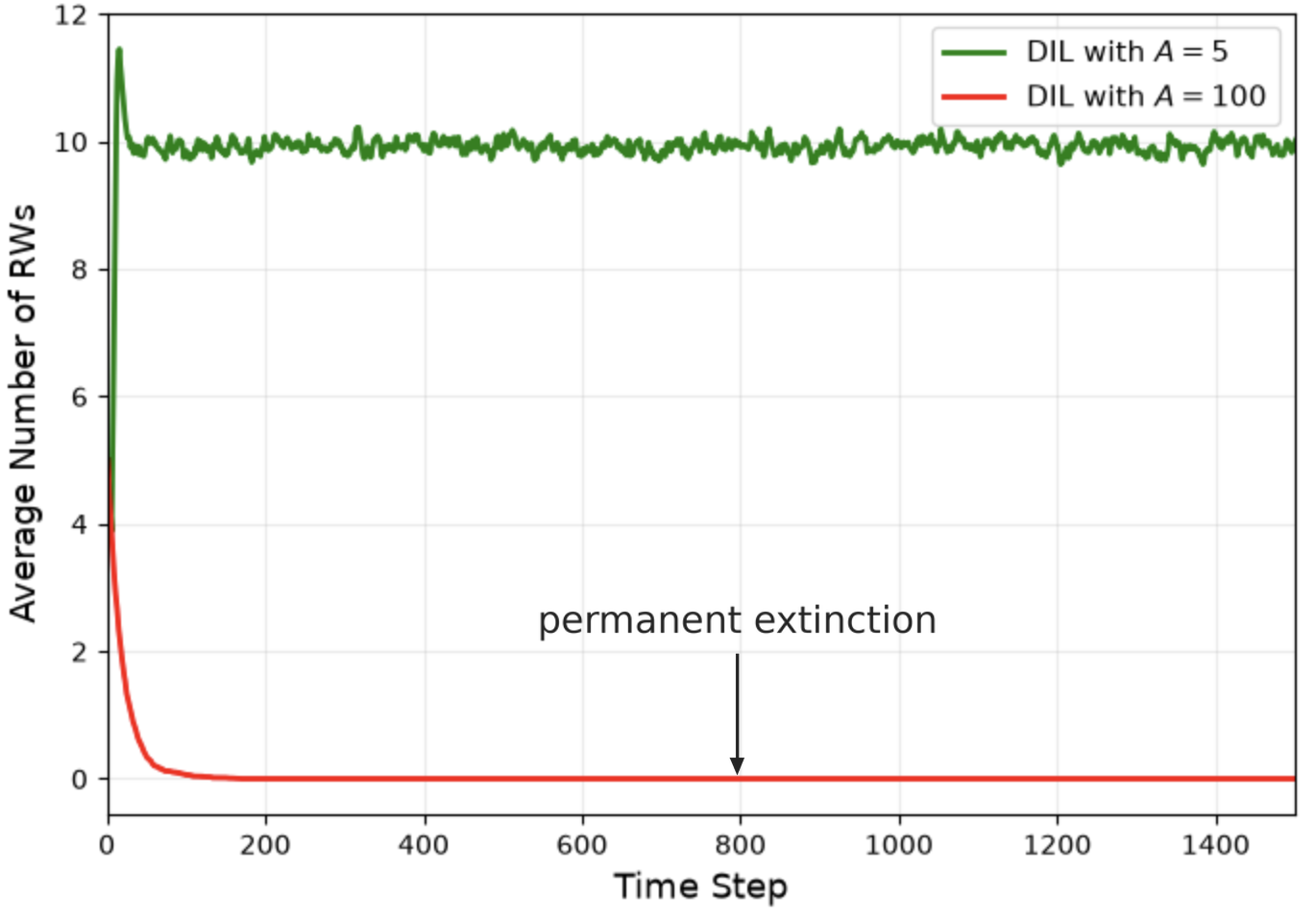}\\
(a) \textsc{DIL}
\end{minipage}\hfill
\begin{minipage}[t]{0.48\linewidth}
\centering
\includegraphics[width=\linewidth]{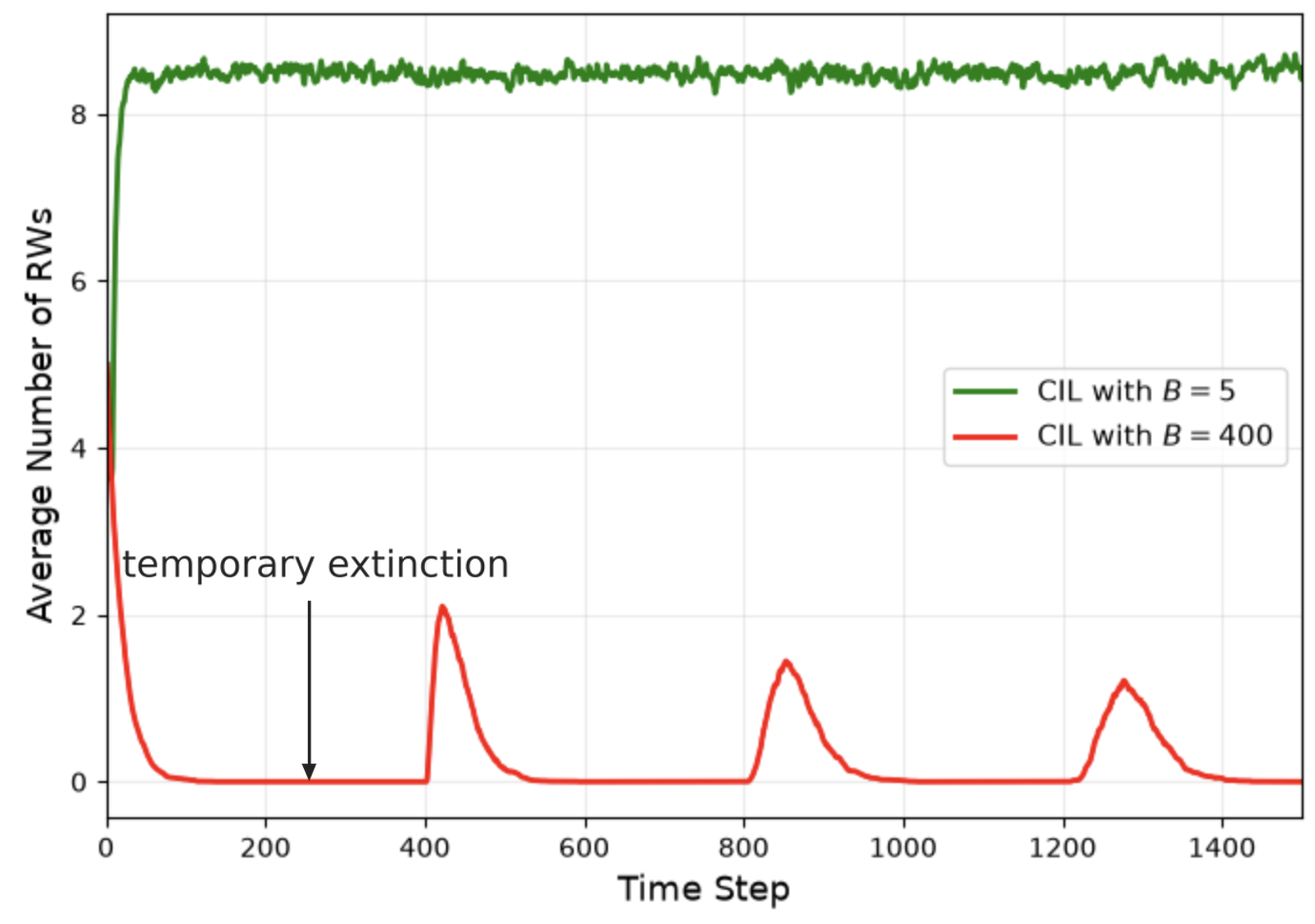}\\
(b) \textsc{CIL}
\end{minipage}
\caption{Average number of active walkers over time on a complete graph with $20$ nodes for (a) \textsc{DIL} at different duplication thresholds $A$ and (b) \textsc{CIL} at different creation thresholds $B$. With \textsc{DIL}, the population can survive for a long time at small $A$ but may die out permanently at large $A$. In contrast, \textsc{CIL} prevents permanent extinction. Temporary extinction is rare at small $B$, whereas at large $B$, the population can repeatedly drop to zero and remain there until new walks are automatically created.}
\label{fig:NumRWs}
\end{figure}

\textsc{Duplicate-if-Late} (\textsc{DIL}) \cite{AC} acts when a walker arrives. If the time since the previous visit exceeds the duplication threshold, the receiving node can duplicate the arriving walker. Both walkers start from the same model, then move and update independently. This duplication rule was originally introduced as \textsc{Average Crossing} (\textsc{AC}) \cite{AC}. Under a Pac-Man attack, \textsc{DIL} has a nonzero probability of extinction for any choice of its parameters. Once all walkers disappear, \textsc{DIL} cannot restart learning because duplication requires an arriving walker. This limitation motivates \textsc{Create-if-Late} (\textsc{CIL}) \cite{chen2026selfcreating}. Once the time since its last visit exceeds the creation threshold, a benign node launches a new walker with a specified probability, using its most recently cached model as the starting point. Because creation does not require an arriving walker, \textsc{CIL} can restart learning even after all active walkers have disappeared. \textsc{DIL} and \textsc{CIL} involve different trade-offs. 
\begin{compactenum}[(a)]
\item \textsc{DIL} (see Fig.~\ref{fig:NumRWs}(a)): \textit{Advantage: No added delay in learning}. Active walkers continue updating their models as they move, and a node can duplicate an eligible walker as soon as it arrives. \textit{Limitations: Nonzero extinction probability at any time}. For any parameter choice, all walkers may disappear, leaving no walker to duplicate.
\item \textsc{CIL} (see Fig.~\ref{fig:NumRWs}(b)): \textit{Advantage: No permanent extinction}. A node can create a walker even when none remain. \textit{Limitations: Delay in learning}. If all walkers disappear, model updates pause until a node creates a new walker. A node may first have to wait for the time since its last visit to exceed the creation threshold.
\end{compactenum}

These trade-offs motivate \textsc{Duplication and Creation} (\textsc{DuC}) algorithm, a hybrid mechanism designed to sustain learning under a Pac-Man attack. Our main contributions are as follows.
\begin{compactenum}[(i)]
\item \textit{\textsc{DuC} as a hybrid mechanism}. The limitations of standalone \textsc{DIL} and \textsc{CIL} motivate us to give the two mechanisms distinct roles within \textsc{DuC} so that it can draw on their complementary strengths. \textsc{DIL} keeps model updates going while walkers remain active, and \textsc{CIL} serves as a backup that can restart learning if all walkers disappear.
\item \textit{New trade-off}. We examine how \textsc{DuC}’s duplication and creation thresholds jointly affect the trade-off between convergence speed and communication overhead. Inspired by Age of Information \cite{kaul2012realtime, chen2022age, chen2026timely}, we define model staleness as a task-independent proxy for progress toward convergence. Lower thresholds generally replenish the walker population sooner, reducing average staleness at the cost of higher communication overhead. Even at comparable communication costs, different threshold pairs can yield different levels of average staleness. 
\item \textit{Empirical validation}. We evaluate \textsc{DuC} on three learning settings across four graph topologies. Across all settings, \textsc{DuC} matches the learning performance of \textsc{DIL} and \textsc{CIL} with small thresholds in roughly the same wall-clock time while using much less communication.
\end{compactenum}

\section{Preliminaries}\label{sec:Preliminaries}
\subsection{Graph and Random Walks}\label{subsec:GraphRW}
We consider a decentralized system consisting of $N$ agents that collaboratively train a global model without any central coordination. The communication topology graph is constructed as a finite graph $\cG \triangleq (\cV, E)$, where the set of agents/nodes is $\cV\triangleq [N]$, and $E \subseteq \binom{\cV}{2}$ denotes the set of edges. Each agent holds local data and communicates only with its neighbors. We assume that one node is malicious and, without loss of generality, index it as node~$1$. Let $\cB\triangleq[N]\backslash\set{1}$ denote the set of benign nodes.

We assume that there is a fixed and identical transition probability matrix $P$ for each RW on this graph. Each RW carries a token message that is processed and passed along the network. At each discrete time step, only the node currently holding a token performs local computation and updates the message. After computation, the current node forwards the token to a randomly selected neighbors based on the transition probability matrix $P$. 
This process continues until a predefined stopping criterion is satisfied.  When multiple RWs are present, each is uniquely identifiable (e.g., via an index $j$) to track their individual progress through the network.

\subsection{The Pac-Man Attack}\label{subsec:Pack-ManAttack}
We consider the \textit{Pac-Man attack} introduced in \cite{AC, chen2026selfcreating}. A malicious nodes, termed Pac-Man, independently terminates each incoming RW with probability $\zeta\in(0, 1]$, without performing the required computation or forwarding the token. Otherwise, it processes and forwards the token normally (see Fig.~\ref{fig:PacMan}). Without a survival mechanism, any finite initial population of RWs is eventually eliminated with probability one, provided that the transition matrix $P$ is irreducible.\footnote{Indeed, on a finite state space, irreducibility ensures that each RW, if not terminated, visits the Pac-Man node infinitely often with probability one.} Consequently, initializing more RWs can delay extinction but cannot prevent it, and learning eventually halts. This motivates the design of a mechanism that enables the learning process to run to completion.

\subsection{Random-Walk Stochastic Gradient Descent}\label{subsec:RWSGD}
In this paper, the global task is defined as the standard distributed optimization problem:
\begin{align}\label{eq:goal0}
\min_{{\bf x}\in\R^m}f({\bf x}) = \min_{{\bf x}\in\R^m} \,\E_{u\sim\pi}\left[f_u({\bf x})\right],\,\,
\end{align}
where each node $u$  possesses a local function $f_u({\bf x})$, $\pi$ is a target sampling distribution, and $m$ is a positive integer. 

Random-walk stochastic gradient descent (RW-SGD) solves this problem \eqref{eq:goal0} through local updates along a walker with transition matrix $P$ and stationary distribution $\pi$ \cite{10.5555/3618408.3618786, doi:10.1137/08073038X, 10.5555/3327546.3327656}.  Such a matrix can be constructed using the Metropolis-Hastings algorithm \cite{doi:10.1137/08073038X}. At time t, the model is updated as:
\begin{align}\label{eq: updatingRW-SGD}
{\bf x}_{t+1} ={\bf x}_t - \gamma_t\hat{g}_{v_t}({\bf x}_t),
\end{align}
where $v_t$ is the node visited by the walker at time $t$, and $\hat{g}_{v_t}({\bf x}_t)$ denotes the gradient or subgradient at that node. The sequence $\set{v_t}_{t\in\N}$ is a RW that evolves according to $P$. 

Under appropriate assumptions \cite{10.5555/3618408.3618786, doi:10.1137/08073038X, 10.5555/3327546.3327656}, RW-SGD converges to a global optimum in the absence of attacks. However, the introduction of a Pac-Man node fundamentally alters the dynamics: by probabilistically terminating incoming RWs, it becomes unclear whether RW-SGD remains convergent. Even if convergence occurs, it is not known a priori whether RW-SGD converges to the true optimum or to a biased solution.

\section{\textsc{DuC}: Resilient Random-Walk Learning}\label{sec:Duc}
We first review \textsc{Duplication-If-Late (DIL)} and \textsc{Creation-If-Late (CIL)}, two mechanisms developed in our prior work to counter the Pac-Man attacks \cite{AC,chen2026selfcreating}. We then present Duc, a decentralized scheme that combines \textsc{DIL} and \textsc{CIL} to enable random-walk learning to run to completion under these attacks, and describe how it operates.

\subsection{Existing Mechanisms: \textsc{DIL} and \textsc{CIL}}

\textsc{DIL}, also called \textsc{Averaging Crossing (AC)} in \cite{AC}, allows each benign node to duplicate a visiting RW after a sufficiently long interval without visits. Each benign node $u$ records its last RW visit time. When one or more RWs arrive after an interval exceeding a node-specific threshold $A_u$, the node selects one uniformly at random and duplicates it with probability $q_a$. The duplicate inherits the selected RW’s model and associated state and then evolves independently. The node updates its last-visit timestamp upon every visit, regardless of whether duplication occurs. Since duplication requires a visiting RW, \textsc{DIL} cannot restart the process after global RW extinction.

\textsc{CIL} \cite{chen2026selfcreating} enables each benign node to create a RW from a locally caches model. Each benign node stores the model of a previously visiting RW and maintains an inactivity clock, which resets upon a visit or successful creation. If no RW visits the benign node $u$ and its inactivity exceeds a threshold $B_u$, the node creates a RW with probability $q_b$, provided a cached state is available. \textsc{CIL} thus allows learning to resume after global RW extinction, although the new RW's cached model may be stale.

Fig.~\ref{fig:NumRWs} shows the number of active walkers over time on a $20$-node complete graph, averaged over $400$ runs. All benign nodes use the same duplication threshold $A$ under \textsc{DIL} and the same creation threshold $B$ under \textsc{CIL}. In Fig.~\ref{fig:NumRWs}(a), the mean population stays near $10$ with $A = 5$ but quickly falls to zero with $A = 100$ and never recovers. In Fig.~\ref{fig:NumRWs}(b), the mean population stays above $8$ with $B = 5$. With $B = 400$, brief bursts of activity are separated by long intervals with essentially no active walks.

\subsection{Design Principle of \textsc{DuC}}

\textsc{DIL} sustains learning without recovery delays while RWs remain active, but it risks permanent extinction. Permanent extinction is unacceptable in applications where learning must continue under attack. The risk is especially apparent at large duplication thresholds, as Fig.~\ref{fig:NumRWs}(a) illustrates. Even with a very small $A$, however, the probability of permanent extinction remains positive \cite{AC}. A small duplication threshold alone, therefore, cannot guarantee that learning will continue. In contrast, \textsc{CIL} enables recovery after extinction, although a large creation threshold can introduce long waiting periods and slow learning.

These complementary properties motivate the design of \textsc{DuC}, which uses \textsc{DIL} as the primary mechanism and \textsc{CIL} as a backup. \textsc{DIL} keeps model updates going by duplicating surviving walks. If the last active walk disappears, \textsc{CIL} can restart learning by automatically creating a new walk from a cached model. The goal is to retain the fast learning enabled by \textsc{DIL} while preventing permanent extinction through \textsc{CIL}.

\subsection{The \textsc{DuC} Scheme}

Each benign node $u$ uses a duplication threshold $A_u$ and a creation threshold $B_u$. It maintains a cached RW state and a single timestamp recording shared by \textsc{DIL} and \textsc{CIL}. The timestamp records the most recent RW visit or successful creation at that node.
Algorithm~\ref{alg:DUC} outlines the scheme. The \textsc{DIL} and \textsc{CIL} rules are given in Algorithm~\ref{alg:AC} and Algorithm~\ref{alg:LC}, respectively.

\begin{algorithm}
\caption{\textsc{DuC} Algorithm}\label{alg:DUC}
\begin{algorithmic}[1]
\State {\bf Input}: The graph $\mathcal{G}$, the thresholds $\set{A_u, B_u}_{u\in\cB}$, the initial recording $L_0^{(u)}=0$ for $u\in\cB$, the duplication probability $q_a$, the creation probability $q_b$, and the initial number and location of RWs.
\For{$t\ge 0$}
\State Apply \textsc{DIL} (Algorithms~\ref{alg:AC}), then \textsc{CIL} (Algorithms~\ref{alg:LC}).
\EndFor
\end{algorithmic}
\end{algorithm}

In each round, a node that receives a RW applies \textsc{DIL} using the elapsed time since its recorded timestamp. The node then sets the timestamp to the current round and refreshes its cache with the state of a visiting RW. A node that receives no RW can apply \textsc{CIL} if it has a cached state and the elapsed time exceeds $B_u$. It sets the timestamp to the current round only if creation succeeds. All resulting RWs perform local model updates and move according to the transition probability matrix $P$.

A node can create a RW even while other walks remain active elsewhere in the network. The creation decision depends only on the node’s cached state and timestamp, so \textsc{DuC} requires no global extinction detection.

\section{Tradeoff between Staleness and Communication Overhead}\label{sec:Tradeoff}

In this section, we define model staleness and communication overhead for \textsc{DuC} and examine their tradeoff.

\subsection{Definitions and Metrics}\label{subsec:defmtrcs}

Let $\cZ_t$ denote the set of active RWs in time step $t$, and let $Z_t=|\cZ_t|$ denote their number.

\subsubsection{Communication Overhead}
Each active RW transmits a token containing its model to a neighboring node once per round. Let $M$ denote the model size, assumed to be the same for all RWs. The communication overhead in round $t$ is proportional to $Z_tM$. Accordingly, the cumulative communication overhead up to time $t$ is proportional to
\begin{align}\label{eq:cumulcomm}
C(t)\propto M\sum_{\tau=1}^{t}Z_\tau
\end{align}
and average communication overhead over $T$ satisfies
\begin{align*}
\bar{C}(T)\propto \frac{M}{T}\sum_{\tau=1}^{T}Z_\tau.
\end{align*}

\subsubsection{Staleness} 
\textit{We introduce staleness as a task-independent proxy for learning process}. We define the staleness of a benign node as the gap between the current time and the cumulative number of updates incorporated into a node's stored model. Let $a_u(t)$ denote the update count of the model stored at benign node $u$ at the end of time $t$. Its staleness is
\begin{align}\label{eq:staleness}
S_u(t)=t-a_u(t).
\end{align}

All nodes and initial RWs start with the same initial model, whose update count is zero. Each local model update increments this count by one. A duplicated RW inherits the update count of the parent RW, while a RW created from a cache inherits the update count of the cached model. 

We define the average staleness over benign nodes and all $T$ time steps as
\begin{align*}
S(T)=\frac{1}{T|\cB|}\sum_{t=1}^{T}\sum_{u\in\cB}S_u(t).
\end{align*}
At a given time step, lower staleness means that the stored model has undergone more updates.

\subsection{Graph Settings}\label{subsec:GraphSet}
We consider four connected graphs, each with $20$ nodes, comprising one Pac-Man node and $19$ benign nodes.
\begin{compactenum}[(i)]
\item A complete graph.
\item A random regular graph with degree $d=5$.
\item A $4\times5$ two-dimensional torus graph, with each node connected to its four nearest neighbors \cite{weisstein_torus_grid}.
\item An \ER graph generated with the edge probability $p=0.2$. 
\end{compactenum}

For all graphs, we use a uniform target sampling distribution, $\pi = (\frac{1}{20},\frac{1}{20},\cdots,\frac{1}{20})$, and $P$ is constructed using the Metropolis–Hastings algorithm  \cite{doi:10.1137/08073038X}.  All benign nodes use the same thresholds, $A_u=A$ and $B_u=B$ for all $u\in\cB$. We set the duplication, creation, and termination probabilities $q_a=q_b=\zeta=1$ and initialize each run with five RWs, i.e., $z_0=5$.

\subsection{Tradeoff}

\begin{figure}[htbp]
\centering
\begin{minipage}[b]{0.45\linewidth}
\centering
\includegraphics[width=\linewidth]{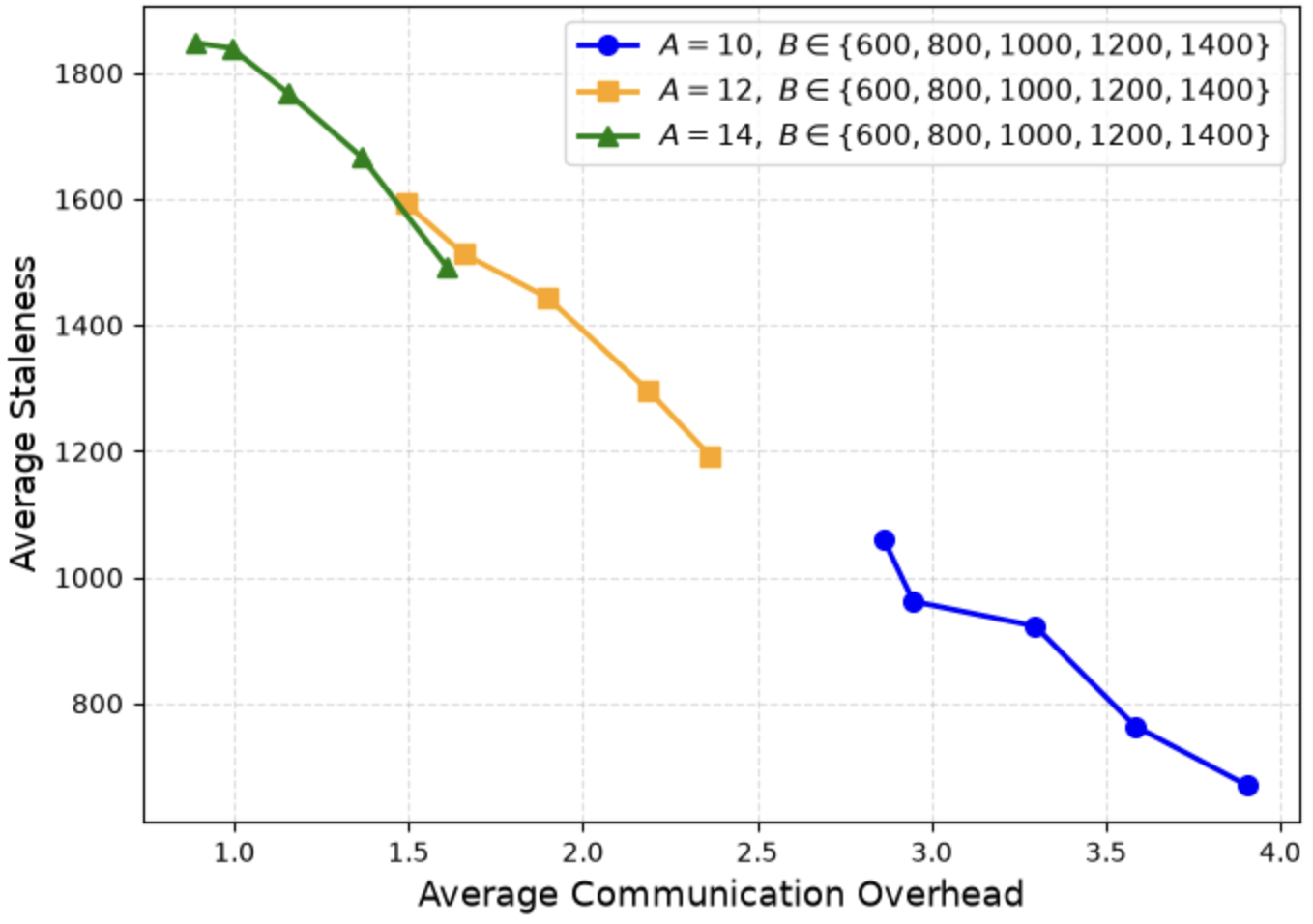}
\caption*{(a) complete graph}
\end{minipage}
\hfill
\begin{minipage}[b]{0.45\linewidth}
\centering
\includegraphics[width=\linewidth]{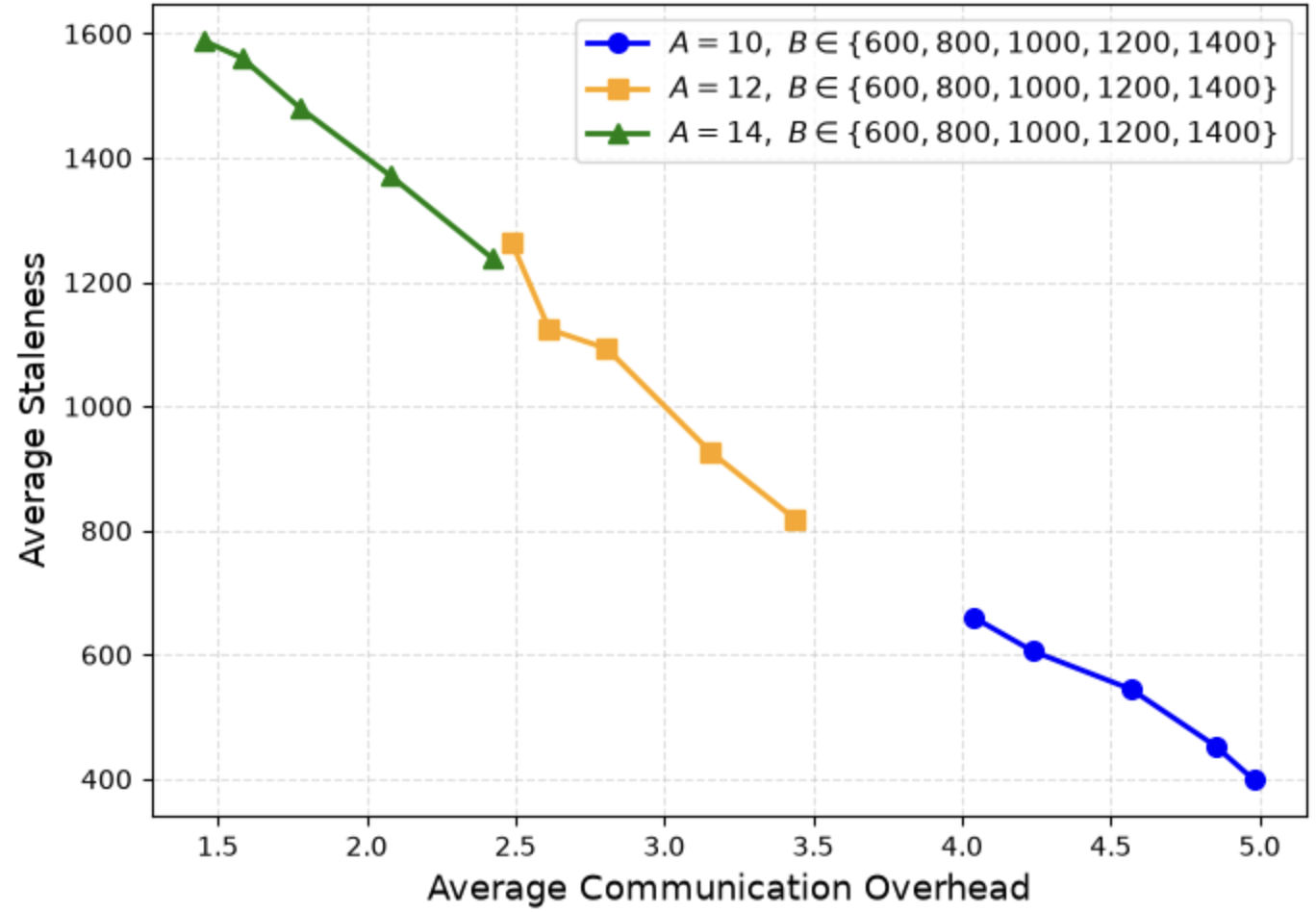}
\caption*{(b) random regular graph}
\end{minipage}
\hfill
\begin{minipage}[b]{0.45\linewidth}
\centering
\includegraphics[width=\linewidth]{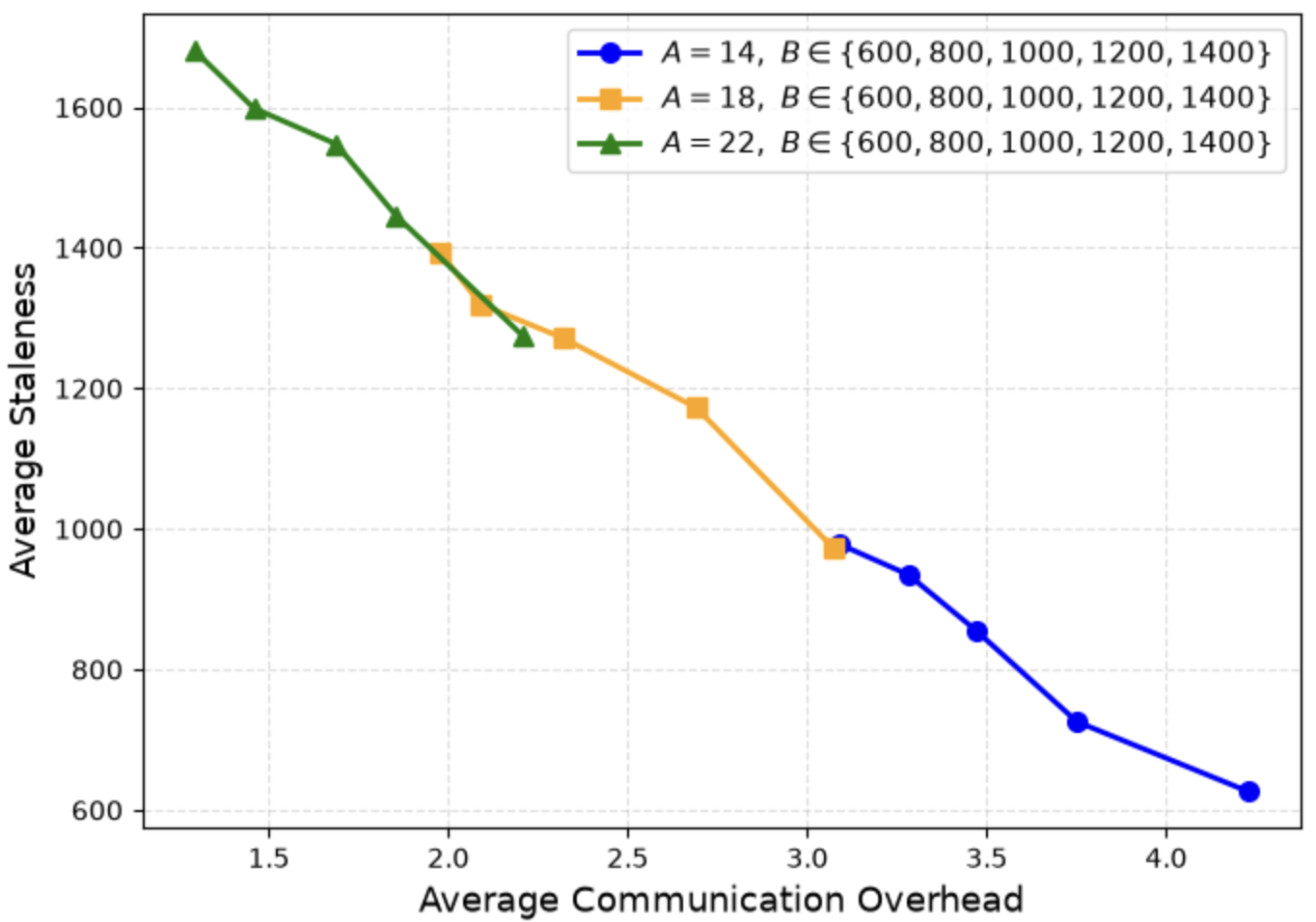}
\caption*{(c) torus graph}
\end{minipage}
\hfill
\begin{minipage}[b]{0.45\linewidth}
\centering
\includegraphics[width=\linewidth]{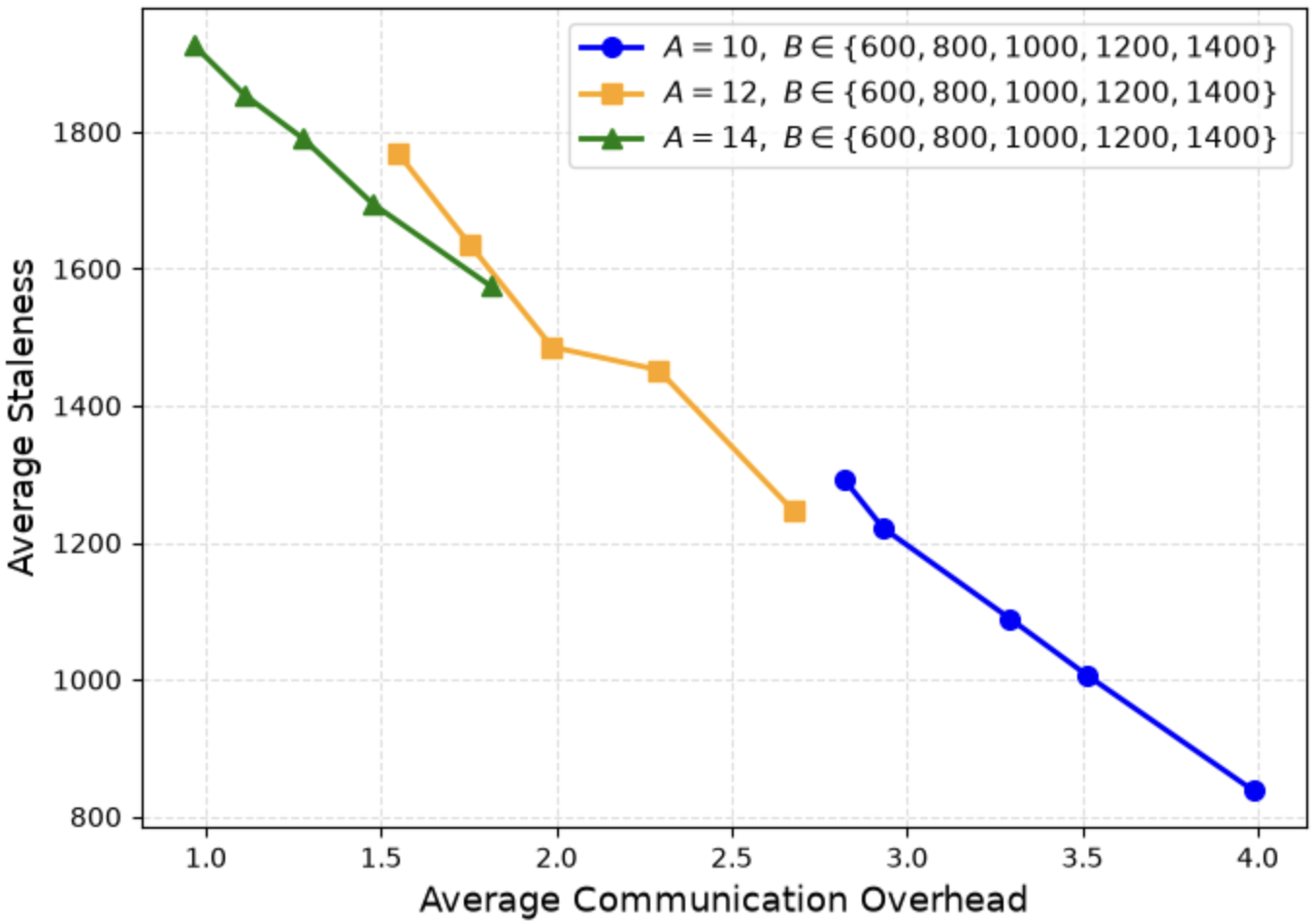}
\caption*{(d) Erd\H{o}s--R\'enyi graph}
\end{minipage}
\caption{A new trade-off between average staleness and average communication overhead enabled by hybrid Duplication and Creation (\textsc{DuC}) through jointly tuning the duplication threshold $A$ and the creation threshold $B$. For all four graphs,  we vary $B\in\set{600,800,1000,1200,1400}$. We use $A \in\set{10, 12, 14}$ in panels (a), (b), and (d), and $A\in\set{14, 18, 22}$ in panel (c). }
\label{fig:CommStal}
\end{figure}

We normalize the model size to $M=1$, so the communication overhead is proportional to the time-average number of RWs.  Each simulation runs for $4000$ rounds, and results are averaged over $400$ independent runs. Fig.~\ref{fig:CommStal} shows the resulting tradeoff across the four graph topologies. For each fixed $A$, average staleness generally decreases approximately linearly as communication overhead increases. Smaller values of $B$ generally yield lower average staleness at a higher communication cost. This is because a smaller $B$ triggers RW creation after shorter periods of inactivity, increasing the RW population and reducing delays in learning.

The   threshold $A$ also shapes the tradeoff. Larger values of $A$ trigger duplication less frequently and generally lead to lower communication overhead and higher staleness. If communication is unconstrained, a simple option is to use either \textsc{DIL} or \textsc{CIL} with a very small threshold, such as $A = 1$ for \textsc{DIL} or $B = 1$ for \textsc{CIL}, so that nodes can replenish the walk population sooner. With a communication budget, the objective is to choose the pair $(A, B)$ that yields the lowest average staleness among the settings that stay within the budget.

The Erd\H{o}s--R\'enyi graph in Fig.~\ref{fig:CommStal}(d) illustrates why $A$ and $B$ should be chosen jointly. One setting with $A = 14$ achieves a staleness of about $1690$ at a communication overhead of about $1.5$, whereas a setting with $A = 12$ has higher staleness, about $1770$, despite using slightly more communication. Thus, smaller $A$ does not necessarily minimize staleness under a given communication budget.

\section{Learning Performance versus Communication Overhead}\label{sec:Effects}

Across well-conditioned linear regression, ill-conditioned linear regression, and MNIST classification, we observe the same qualitative trade-off between convergence speed and cumulative communication. \textsc{DuC} reaches comparable learning performance in roughly as many time steps as \textsc{DIL} with $A = 5$ and \textsc{CIL} with $B = 5$, while requiring less communication to reach that level. These results provide an \textit{empirical proof of concept} for the design principle behind \textsc{DuC}. The code accompanying this work is publicly available on GitHub~\cite{chen2026duc_code}.

\subsection{Learning Settings} We evaluate learning performance on two synthetic linear regression tasks and the MNIST classification benchmark. The graph setting is provided in Section~\ref{subsec:GraphSet}.

\subsubsection{Synthetic Linear Regression} 

In both settings, each of the $20$ nodes holds a single data point $(x_u, y_u)$, where $x_u$ is a $10$-dimensional feature vector. Node $u$ has the local squared-error loss $f_u(w) = (x_u^\top w + b - y_u)^2$,
where $(w, b)$ denotes the model parameters. Upon visiting a benign node, a RW performs one gradient update using that node’s sample, with a learning rate of $10^{-3}$.

In the first setting, we independently sample the feature vectors $x_u$ and the ground-truth weight vector $w^*$ from $\cN(0, 5I)$. We generate labels as $y_u = x_u^\top w^* + b^* + \epsilon_u$, where $\epsilon_u$ is independent Gaussian noise with a mean of zero and a standard deviation of $0.1$. The initial weight vector is sampled from $\cN(0, I)$.

We also consider an ill-conditioned task \cite{boyd2004convex}, on which learning converges more slowly than in the standard setting. We construct a feature matrix $X$ whose rows are the node feature vectors and whose normalized Gram matrix $\frac{X^\top X}{20}$ has geometrically spaced eigenvalues from $5$ to $\frac{1}{6}$. We generate noiseless labels as $y_u = x_u^\top w^* + b^*$, and choose $w^*$ so that each eigendirection of $\frac{X^\top X}{20}$ contributes equally to the initial squared error associated with the weights. Both the weights and the bias are initialized to zero. 

\subsubsection{MNIST Classification}

We use MNIST, a handwritten digit classification dataset with ten classes \cite{deng2012mnist}, and randomly partition its training set equally among the 20 nodes under an \iid setting. Let $\cD_u$ denote the local training set at node $u$. We adopt a multilayer perceptron with a $784$-dimensional input, one hidden layer of $128$ units with ReLU activation, and a $10$-dimensional output \cite{lecun1998gradient}. The local objective is the empirical cross-entropy loss $f_u(w) = \frac{1}{|\cD_u|}\sum_{({\bf x}, y)\in\cD_u}\ell(w; {\bf x}, y)$, where $w$ denotes all model parameters and $\ell(w; {\bf x}, y)$ is the cross-entropy loss for one example. Upon visiting a benign node, a RW trains for one epoch on its local data using a batch size of $256$ and the $\mathtt{torch.optim.Adam}$ optimizer with a learning rate of $10^{-3}$. Every $50$ rounds and at the final round, we evaluate each node’s stored model on the shared held-out test set and report the average accuracy across all $20$ nodes.

\subsection{Performance Metrics}\label{subsec:metrics}
\subsubsection{Mean Squared Error for Linear Regression}
At each round $t$, we evaluate every active RW's model on the full dataset of $N$ samples. Let $w_k(t)$ and $b_k(t)$ denote the weight vector and bias of the model it carries at time $t$. The model’s prediction on the input held by node $u$ and its global MSE are given by
\begin{align*}
\hat{y}_{k,u}(t) =& w_k(t)^\top x_{u} + b_k(t)\\
\text{MSE}_k(t) =& \frac{1}{N}\sum_{u\in\cV}\left(\hat{y}_{k,u}(t) - y_u\right)^2,
\end{align*}
The run-level error is the mean of these errors across the current active RWs:
\begin{align*}
\text{MSE}(t) = \left\{
\begin{aligned}
&\frac{1}{Z_t}\sum_{k\in\cZ_t}\text{MSE}_k(t)&&Z_t>0\\
&\text{MSE}(t-1)&&Z_t=0. 
\end{aligned}
\right.
\end{align*}

\subsubsection{Test Accuracy for MNIST Classification}
Every $50$ rounds and at the final round, we evaluate each active RW’s model on the shared test set $\cD_{\text{test}}$. Let $\hat{y}_k(x, t)$ denote the class with the highest predicted score for image $x$ under RW $k$’s model. Its test accuracy is
\begin{align*}
\text{Acc}_k(t) = \frac{1}{|\cD_{\text{test}}|} \sum_{(x,y)\in\cD_{\text{test}}} \mathbf{1}\{\hat{y}_k(x,t)=y\}.
\end{align*}
We report the average test accuracy across active RWs,
\begin{align*}
\text{Acc}(t) = \frac{1}{Z_t}\sum_{k\in\cZ_t}\text{Acc}_k(t).
\end{align*}
When no RWs are active, we retain the accuracy recorded at the previous evaluation.

\subsection{Learning Performance on Well-Conditioned Linear Regression}\label{subsec:WellConditioned}

\begin{figure}[htbp]
\centering
\begin{minipage}[b]{0.45\linewidth}
\centering
\includegraphics[width=\linewidth]{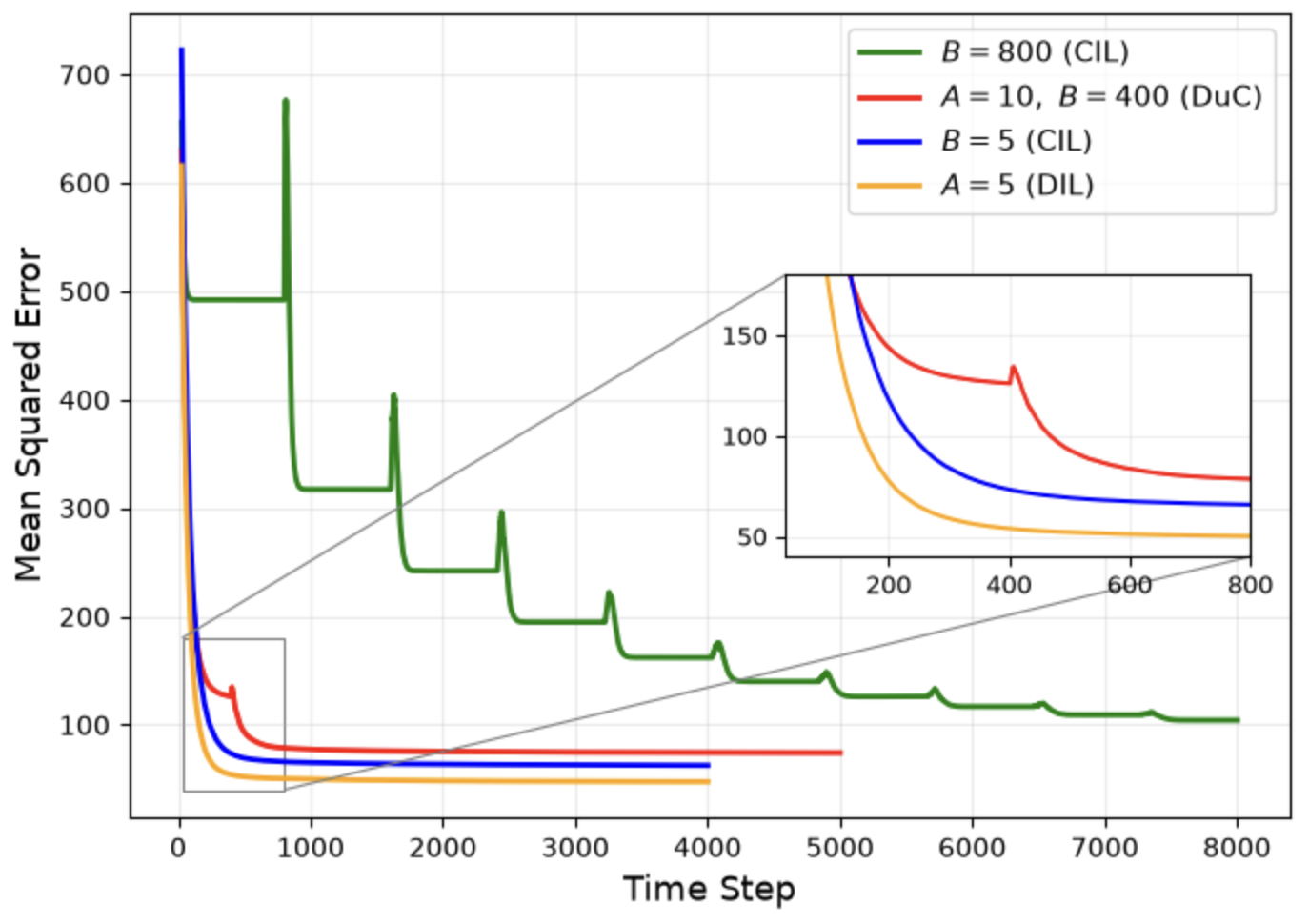}
\caption*{(a)}
\end{minipage}
\hfill
\begin{minipage}[b]{0.45\linewidth}
\centering
\includegraphics[width=\linewidth]{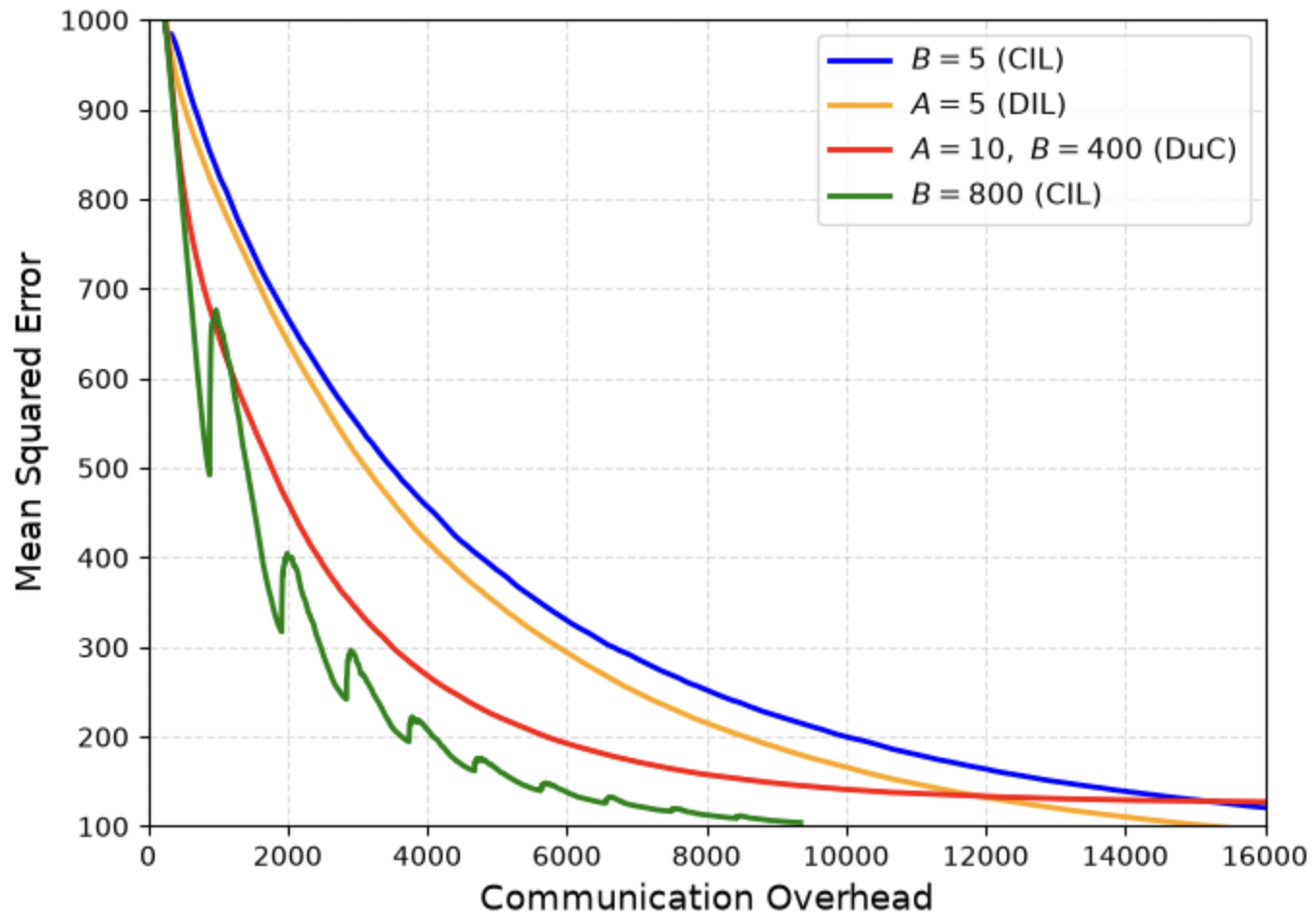}
\caption*{(b)}
\end{minipage}
\caption{Convergence on the complete graph for well-conditioned linear regression. MSE is plotted against (a) elapsed time steps and (b) cumulative communication overhead for \textsc{DIL} with $A = 5$, \textsc{CIL} with $B = 5$ or $B = 800$, and \textsc{DuC} with $(A, B) = (10, 400)$. The inset in (a) magnifies the first $800$ time steps, during which \textsc{DuC} reduces the error on a timescale comparable to \textsc{DIL} with $A = 5$ and \textsc{CIL} with $B = 5$. The flat segments for \textsc{CIL} with $B = 800$ mark periods of temporary RW extinction, when model updates stop until new walks are created. These pauses delay convergence in time steps but add no walk communication. In (b), \textsc{CIL} with $B = 800$ therefore reaches a low MSE with the least cumulative communication, followed by \textsc{DuC}, \textsc{DIL} with $A = 5$, and \textsc{CIL} with $B = 5$.}
\label{fig:WellLin_com}
\end{figure}

On the complete graph, Fig.~\ref{fig:WellLin_com}(a) shows how quickly each scheme reduces the MSE over time.  Each simulation runs for $4000$ rounds, and results are averaged over $400$ independent runs. \textsc{DIL} with $A = 5$ and \textsc{CIL} with $B = 5$ reduce the error sharply in the first few hundred time steps and then level off. \textsc{DuC} with $(A, B) = (10, 400)$ reduces the error on a similar timescale. \textsc{CIL} with $B = 800$ follows a different pattern. Its MSE remains flat whenever the RW population drops to zero, then decreases once new walks are created and updates resume. The brief spikes at some restarts are consistent with newly created walks inheriting older cached models. The repeated pauses leave \textsc{CIL} with $B = 800$ reducing its error over several thousand time steps.

Fig.~\ref{fig:WellLin_com}(b) plots MSE versus cumulative communication. In the early stage of learning, \textsc{CIL} with $B = 800$ requires the least communication to reach a given MSE, followed by \textsc{DuC}. \textsc{DIL} with $A = 5$ and \textsc{CIL} with $B = 5$ both require substantially more communication. For example, to reach an MSE of about $150$, \textsc{CIL} with $B = 800$ uses roughly $6000$ units of communication and \textsc{DuC} uses about $800$, while \textsc{DIL} with $A = 5$ and \textsc{CIL} with $B = 5$ use roughly $12000$ and $14000$, respectively.

\begin{figure}[htbp]
\centering
\begin{minipage}[b]{0.45\linewidth}
\centering
MSE vs. time steps\par
\vspace{2mm}
\includegraphics[width=\linewidth]{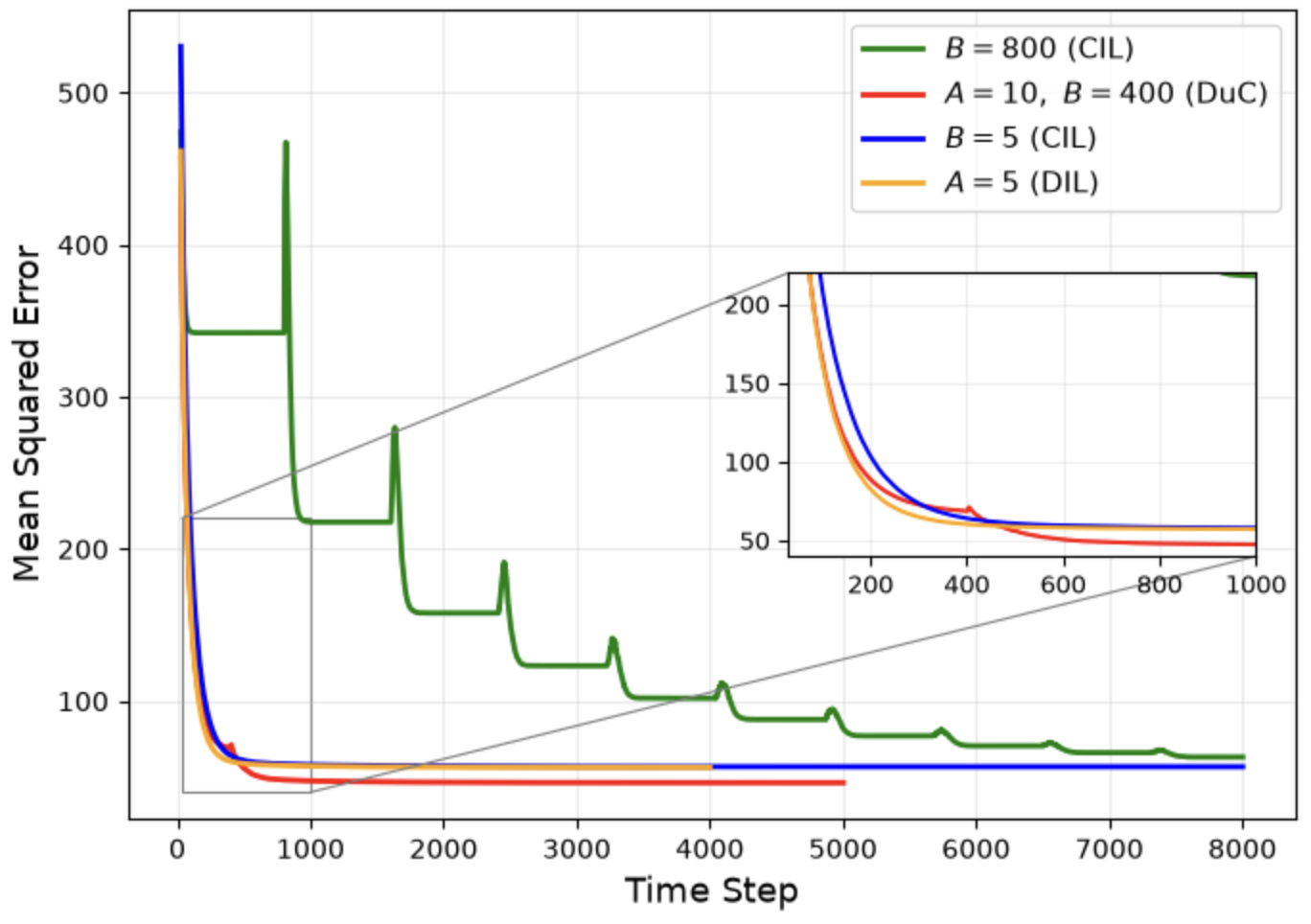}
\caption*{(a) Random regular graph}
\end{minipage}
\hfill
\begin{minipage}[b]{0.45\linewidth}
\centering
MSE vs. communication\par
\vspace{2mm}
\includegraphics[width=\linewidth]{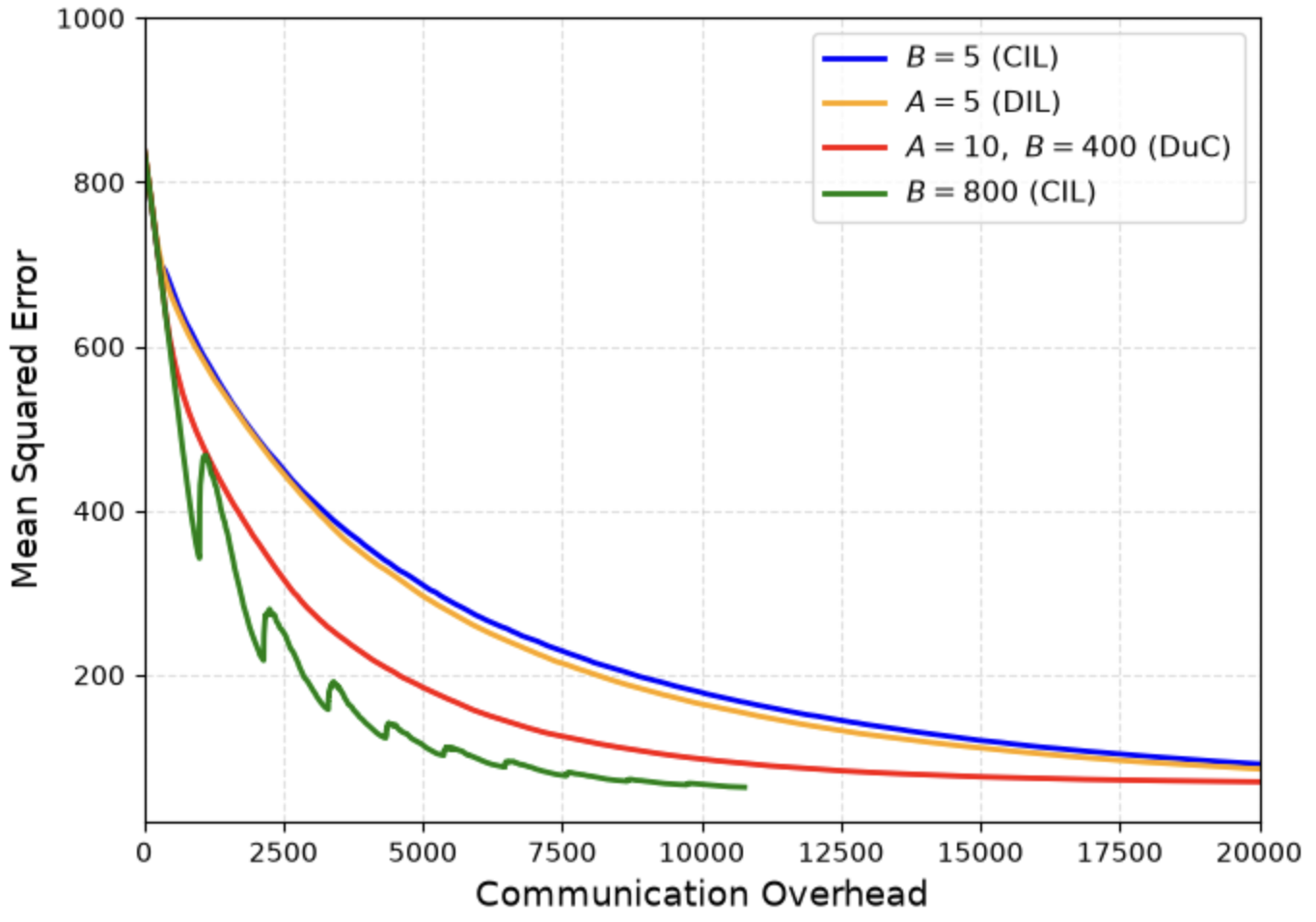}
\caption*{(b) Random regular graph}
\end{minipage}

\begin{minipage}[b]{0.45\linewidth}
\centering
\includegraphics[width=\linewidth]{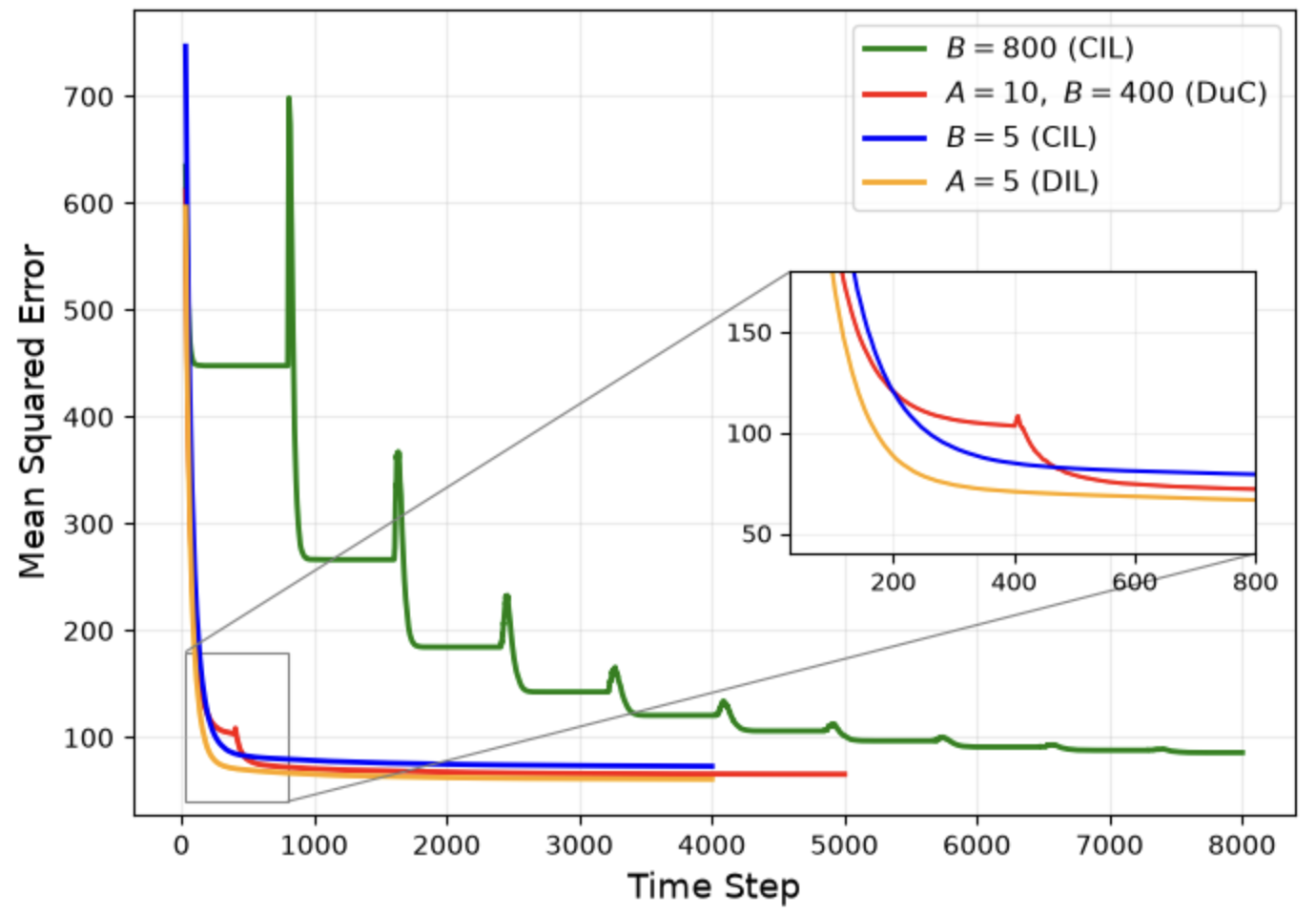}
\caption*{(c) Torus graph}
\end{minipage}
\hfill
\begin{minipage}[b]{0.45\linewidth}
\centering
\includegraphics[width=\linewidth]{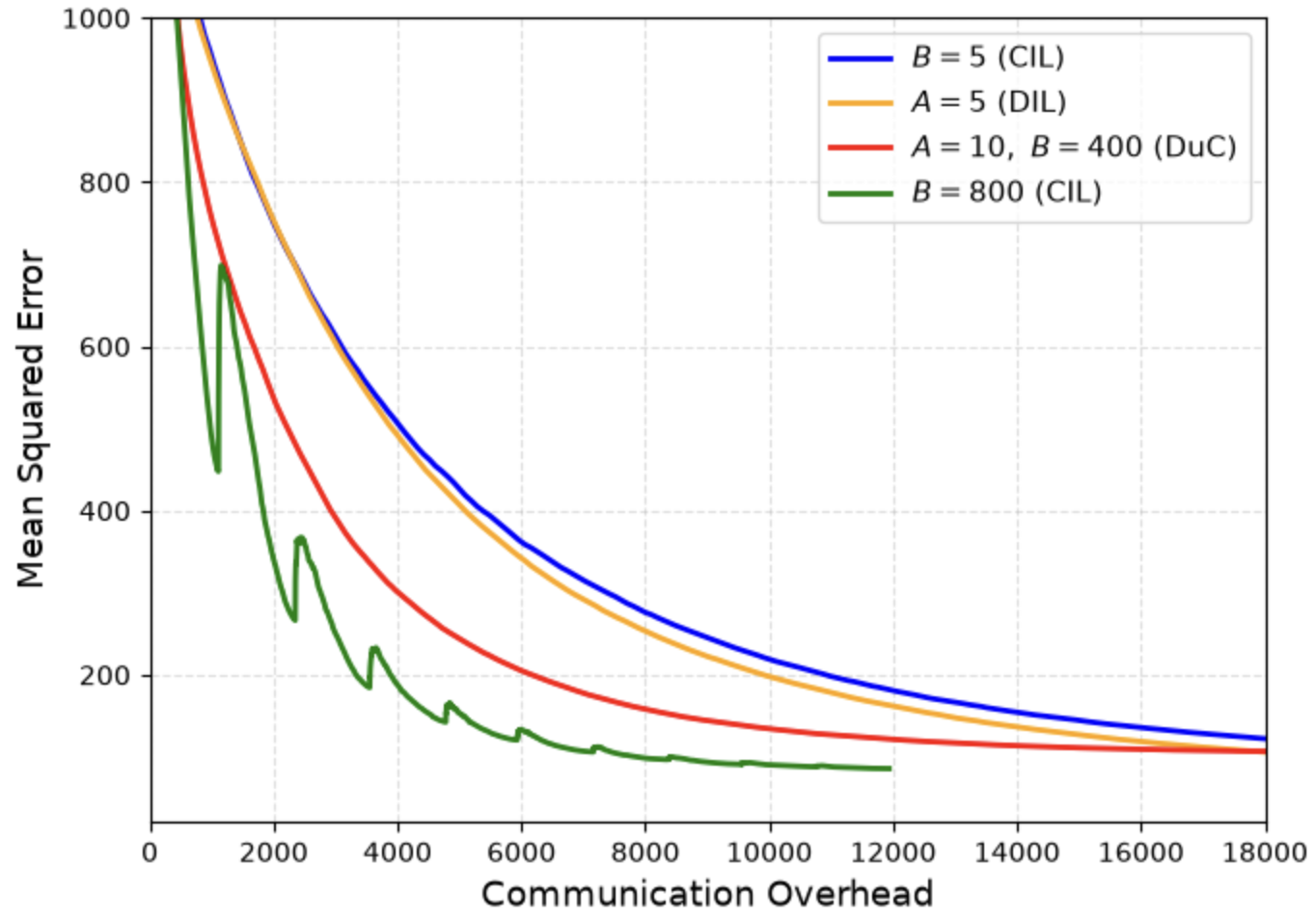}
\caption*{(d) Torus graph}
\end{minipage}

\begin{minipage}[b]{0.45\linewidth}
\centering
\includegraphics[width=\linewidth]{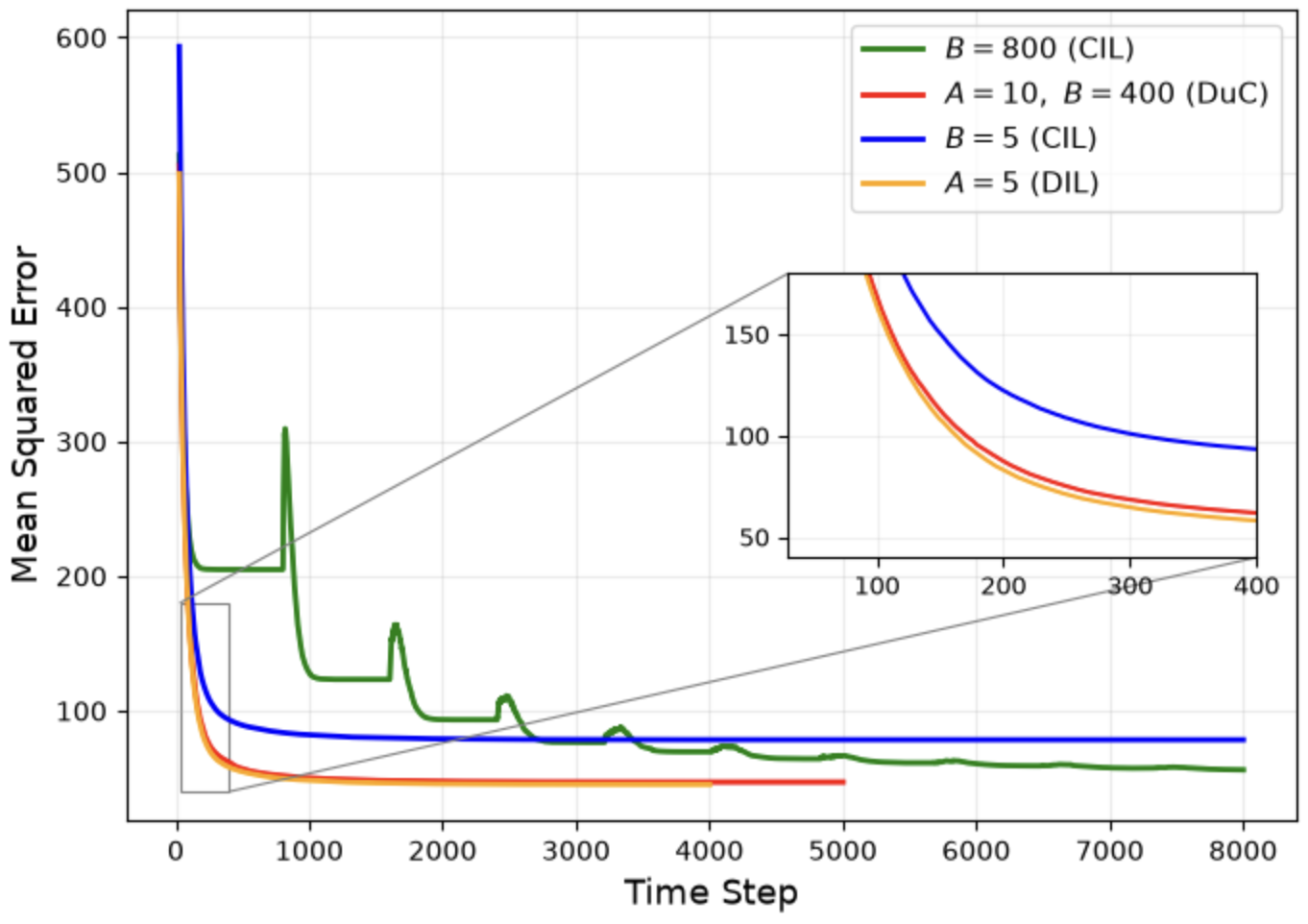}
\caption*{(e) Erd\H{o}s--R\'enyi graph}
\end{minipage}
\hfill
\begin{minipage}[b]{0.45\linewidth}
\centering
\includegraphics[width=\linewidth]{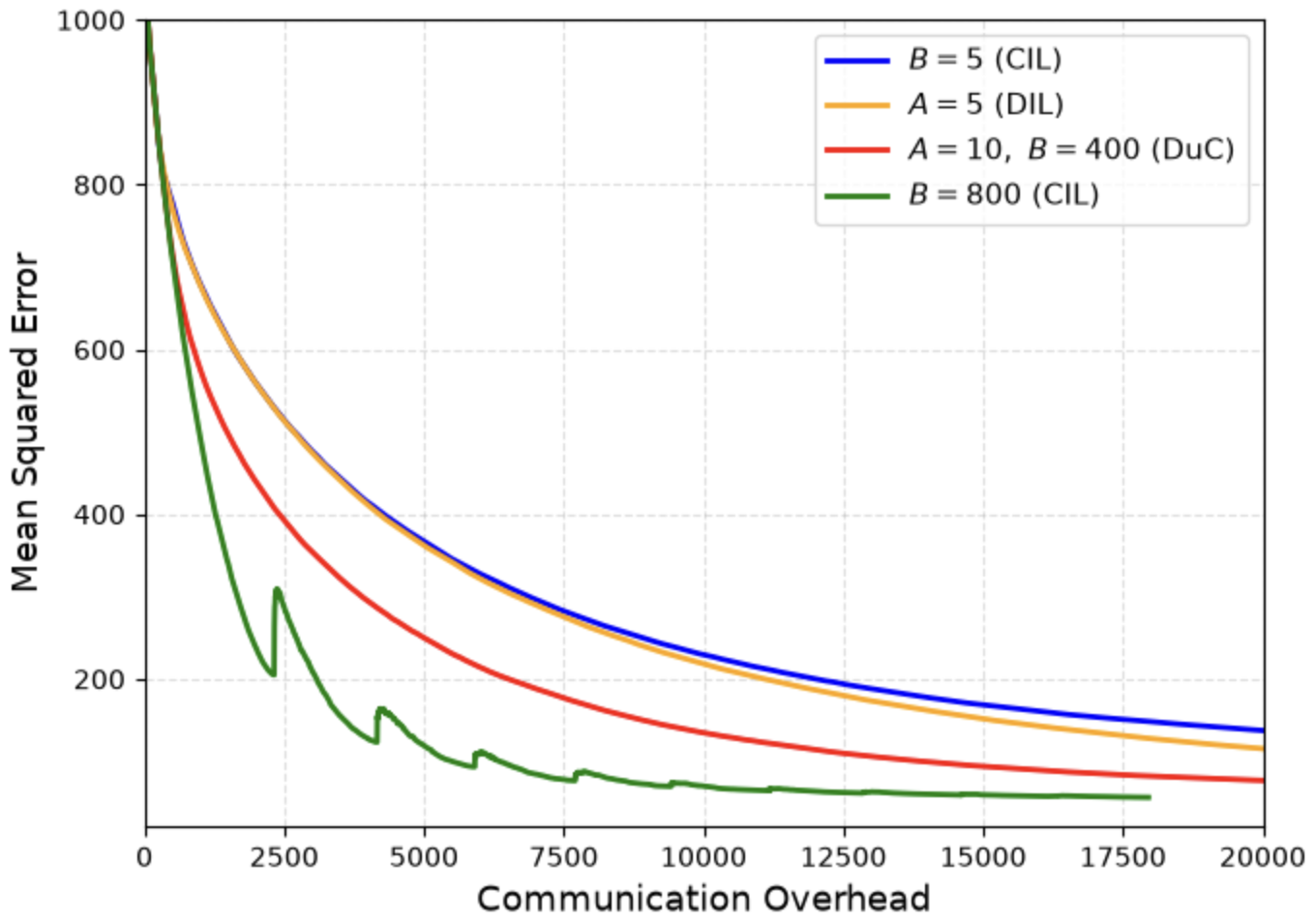}
\caption*{(f) Erd\H{o}s--R\'enyi graph}
\end{minipage}
\caption{(a), (c), (e): MSE v.s time steps for well-conditioned linear regression on random regular, torus, and Erd\H{o}s--R\'enyi graph graphs, respectively. (b), (d), (f): MSE v.s communication overhead for well-conditioned linear regression on random regular, torus, and Erd\H{o}s--R\'enyi graph graphs, respectively.}
\label{fig:PerWell}
\end{figure}

As shown in Fig.~\ref{fig:PerWell}, the random regular, torus, and Erd\H{o}s--R\'enyi graphs show the same qualitative trade-off. \textsc{CIL} with $B = 800$ uses less communication to reach a given early-stage MSE but takes longer in time steps. \textsc{DuC} reduces the error on a timescale comparable to the small-threshold configurations while reaching comparable early-stage MSE levels with less communication. In summary, these results show that \textsc{DuC} can reduce communication expenditure while maintaining fast learning, making it a more attractive choice than either pure DIL or pure CIL when communication efficiency is a primary concern.

\subsection{Learning Performance on ill-Conditioned Linear Regression}\label{subsec:illConditioned}

\begin{figure}[htbp]
\centering
\begin{minipage}[b]{0.45\linewidth}
\centering
\includegraphics[width=\linewidth]{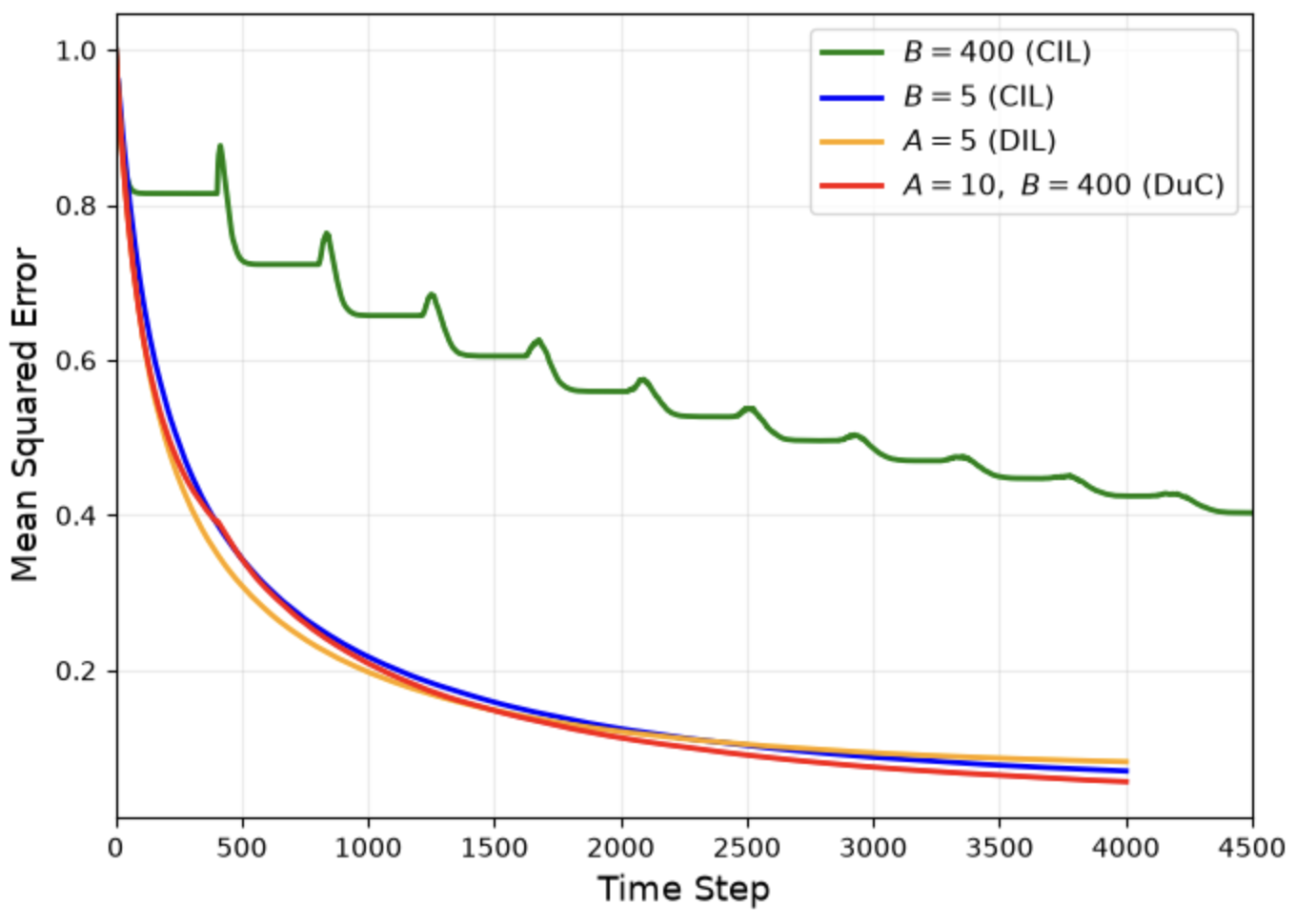}
\caption*{(a)}
\end{minipage}
\hfill
\begin{minipage}[b]{0.45\linewidth}
\centering
\includegraphics[width=\linewidth]{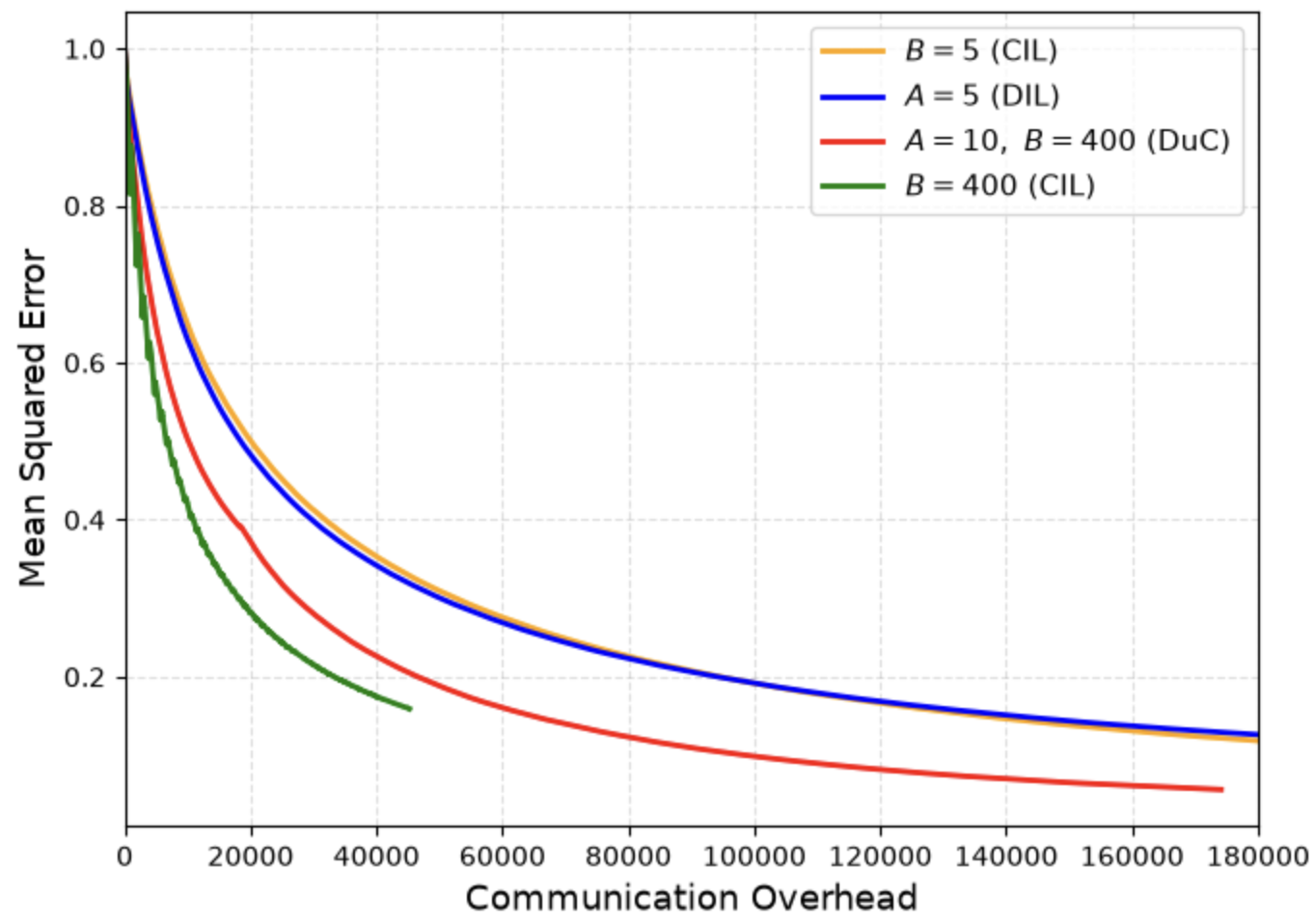}
\caption*{(b)}
\end{minipage}
\caption{Convergence of ill-conditioned linear regression on the complete graph. MSE is plotted against (a) elapsed time steps and (b) cumulative communication for \textsc{DIL} with $A = 5$, \textsc{CIL} with $B = 5$ or $B = 400$, and \textsc{DuC} with $(A, B) = (10, 400)$. In (a), \textsc{DuC} reduces the error at a rate comparable to \textsc{DIL} with $A = 5$ and \textsc{CIL} with $B = 5$. The flat segments for \textsc{CIL} with $B = 400$ mark periods of temporary RW extinction, during which model updates stop until a new walk is created. In (b), \textsc{CIL} with $B = 400$ requires the least communication to reach a given MSE over the range shared by all four configurations, followed by \textsc{DuC}. \textsc{DIL} with $A = 5$ and \textsc{CIL} with $B = 5$ require substantially more communication to reach the same error levels.}
\label{fig:illlin_com}
\end{figure}

Fig.~\ref{fig:illlin_com}(a) plots MSE against time for ill-conditioned linear regression on the complete graph. Each simulation runs for $4000$ rounds, and the results are averaged over $400$ independent runs. \textsc{DuC} with $(A, B) = (10, 400)$ tracks \textsc{DIL} with $A = 5$ and \textsc{CIL} with $B = 5$ closely as the error declines throughout training. With \textsc{CIL} at $B = 400$, error reduction occurs in bursts separated by flat intervals. During these intervals, the RW population is temporarily extinct, and model updates stop until a new walk is created. Because the ill-conditioned problem requires sustained training, these interruptions leave \textsc{CIL} with $B = 400$ at an MSE above $0.4$ after $4000$ rounds, while the other three configurations reach an MSE below $0.1$.

Fig.~\ref{fig:illlin_com}(b) plots MSE against cumulative communication. \textsc{CIL} with $B = 400$ uses the least communication at a given MSE, followed by \textsc{DuC}. \textsc{DIL} with $A = 5$ and \textsc{CIL} with $B = 5$ have nearly overlapping curves and use substantially more communication. Across the two panels, \textsc{DuC} reaches the same MSE in roughly as many rounds as the two small-threshold configurations, with less communication.

\begin{figure}[htbp]
\centering
\begin{minipage}[b]{0.45\linewidth}
\centering

MSE vs. time steps\par
\vspace{2mm}
\includegraphics[width=\linewidth]{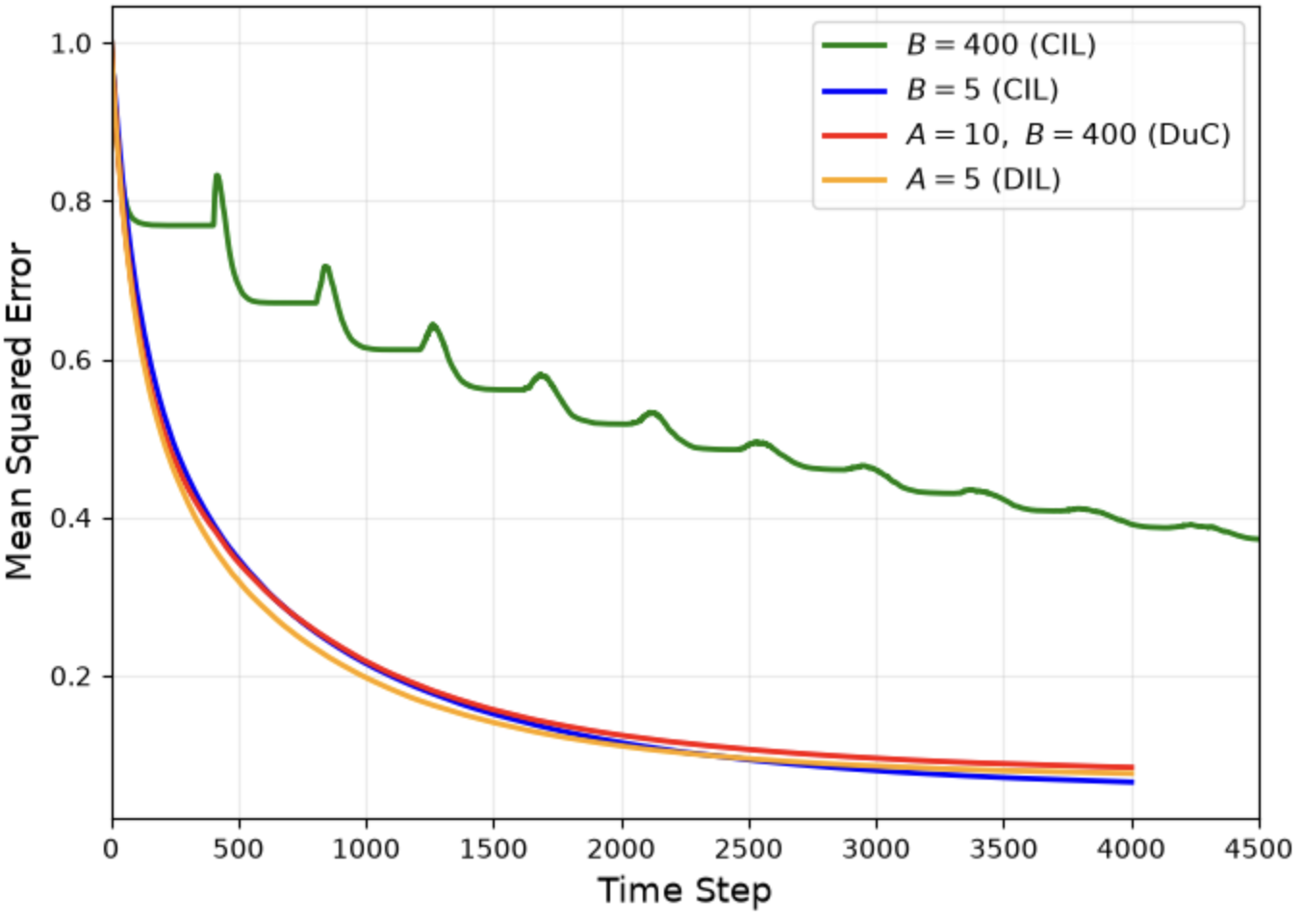}
\caption*{(a) Random regular graph}
\end{minipage}
\hfill
\begin{minipage}[b]{0.45\linewidth}
\centering
MSE vs. communication\par
\vspace{2mm}
\includegraphics[width=\linewidth]{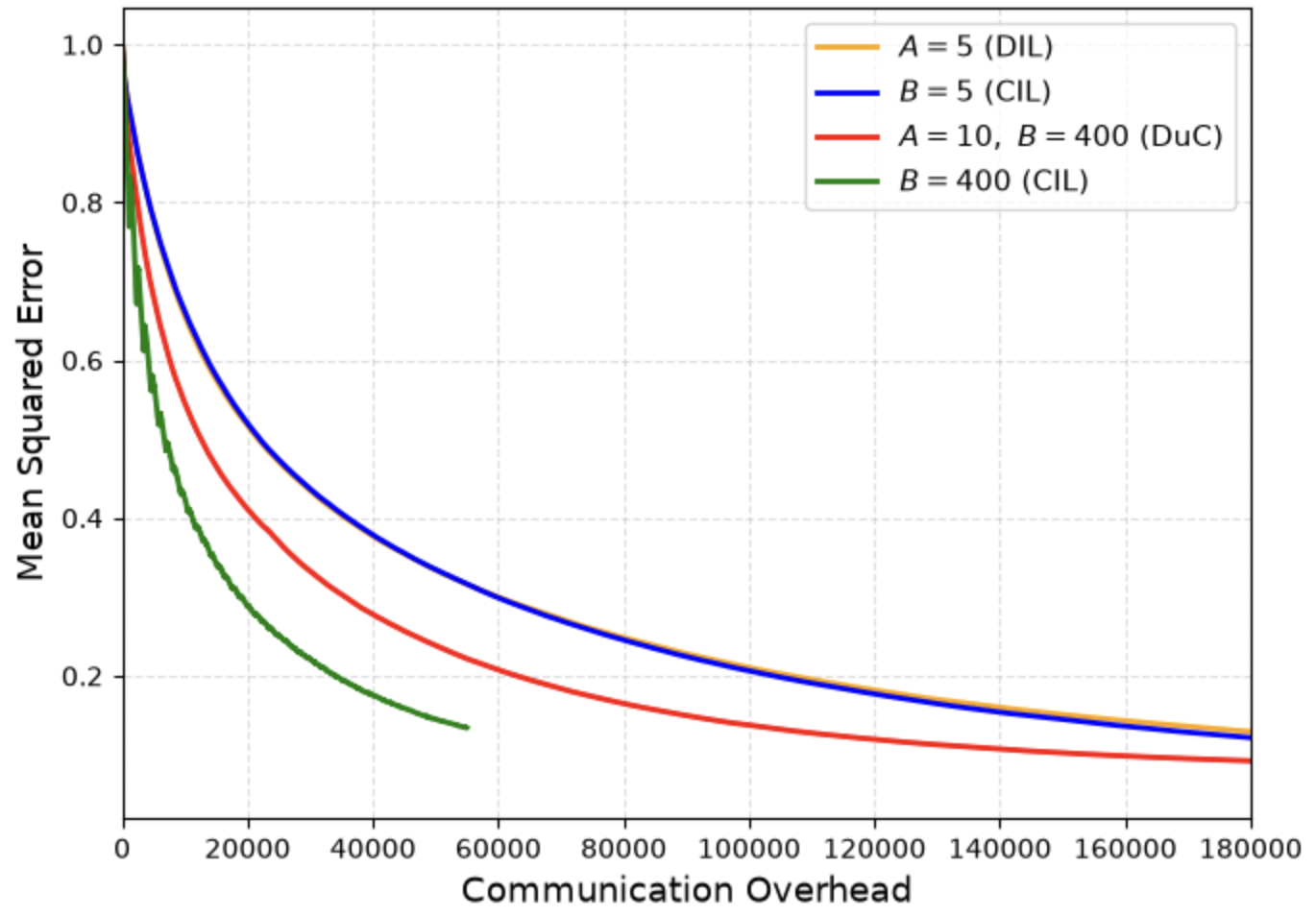}
\caption*{(b) Random regular graph}
\end{minipage}

\par\vspace{1mm}

\begin{minipage}[b]{0.45\linewidth}
\centering
\includegraphics[width=\linewidth]{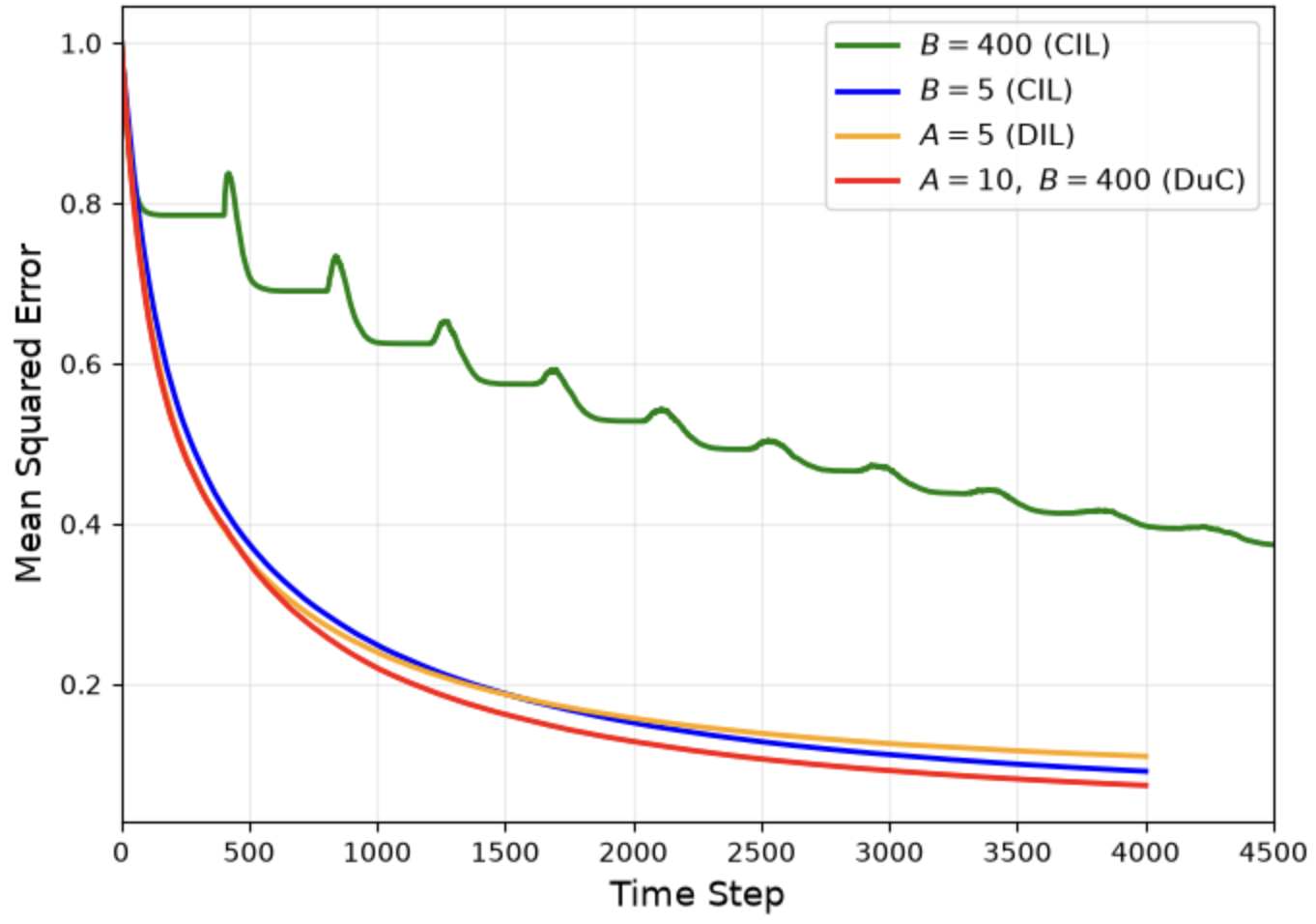}
\caption*{(c) Torus graph}
\end{minipage}
\hfill
\begin{minipage}[b]{0.45\linewidth}
\centering
\includegraphics[width=\linewidth]{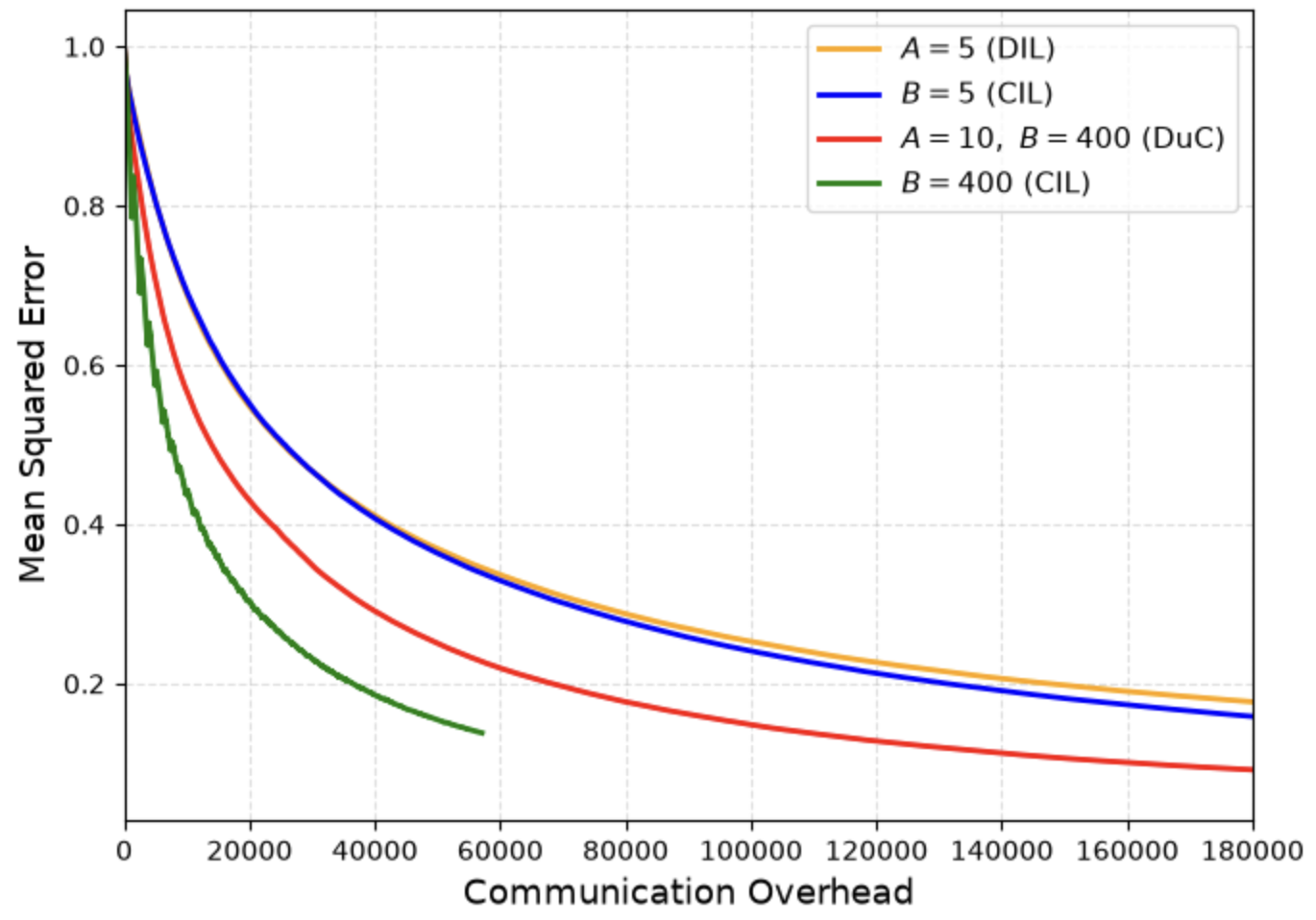}
\caption*{(d) Torus graph}
\end{minipage}
\begin{minipage}[b]{0.45\linewidth}

\par\vspace{1mm}

\includegraphics[width=\linewidth]{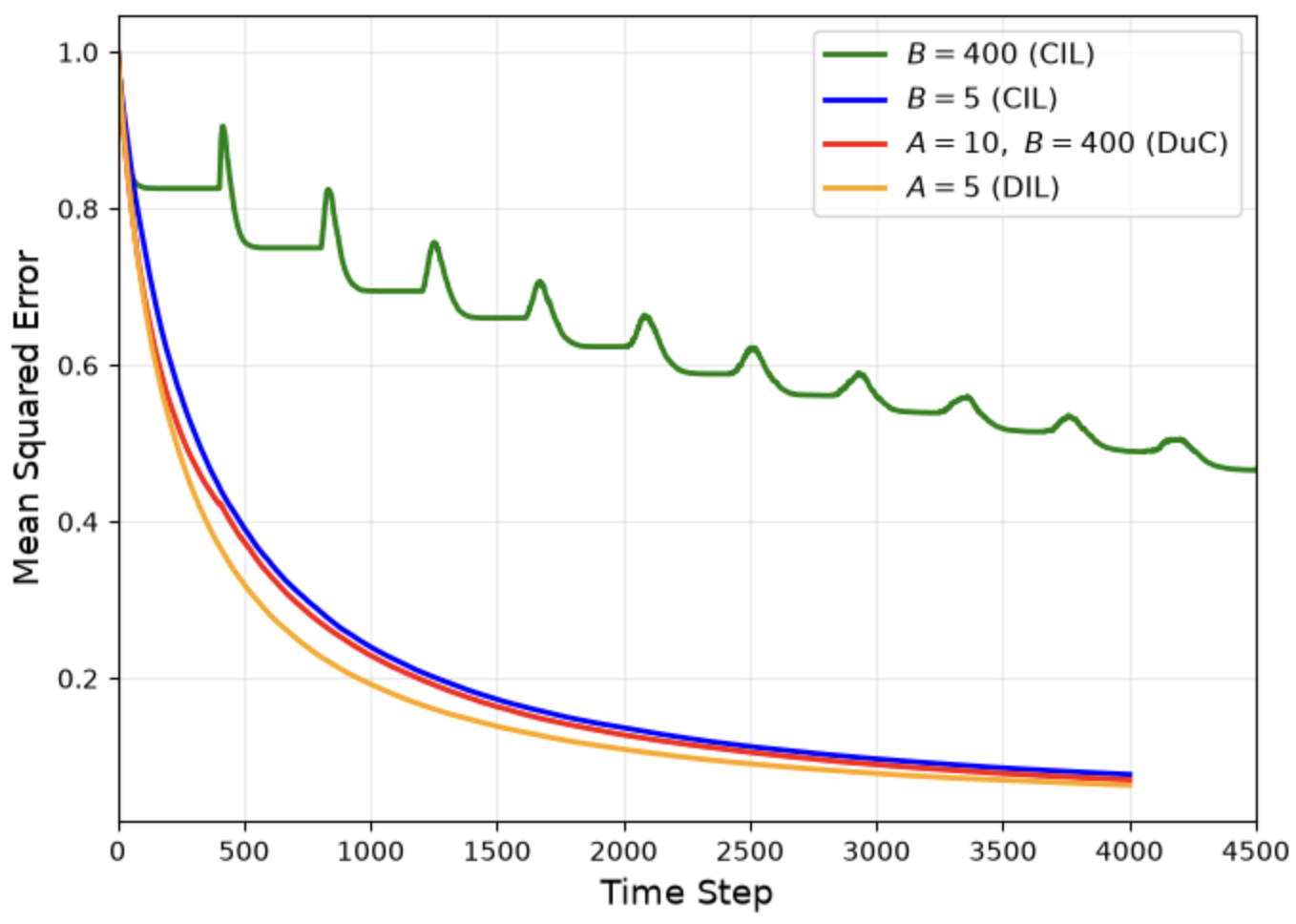}
\caption*{(e) Erd\H{o}s--R\'enyi graph}
\end{minipage}
\hfill
\begin{minipage}[b]{0.45\linewidth}
\centering
\includegraphics[width=\linewidth]{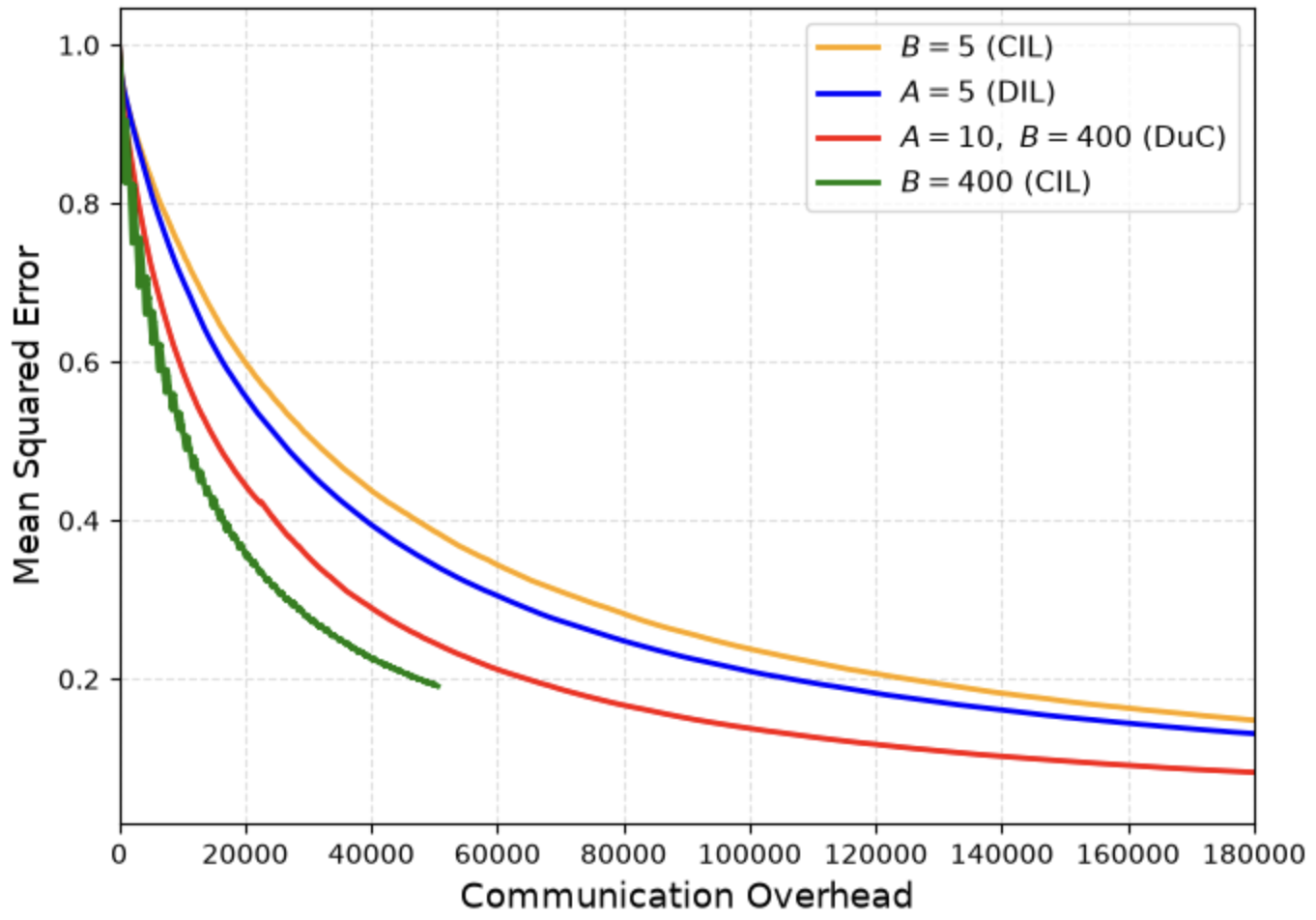}
\caption*{(f) Erd\H{o}s--R\'enyi graph}
\end{minipage}
\caption{(a), (c), (e): MSE v.s time steps for ill-conditioned linear regression on random regular, torus, and Erd\H{o}s--R\'enyi graph graphs, respectively. (b), (d), (f): MSE v.s communication overhead for ill-conditioned linear regression on random regular, torus, and Erd\H{o}s--R\'enyi graph graphs, respectively.}
\label{fig:illlin}
\end{figure}

The same trade-off appears on the random regular, torus, and Erd\H{o}s--R\'enyi graphs (see Fig.~\ref{fig:illlin}). \textsc{DuC} reaches comparable MSE in roughly as many time steps as \textsc{DIL} with $A = 5$ and \textsc{CIL} with $B = 5$, while requiring less cumulative communication.

\subsection{Learning Performance on MNIST Classification}

\begin{figure}[htbp]
\centering
\begin{minipage}[b]{0.45\linewidth}
\centering
\includegraphics[width=\linewidth]{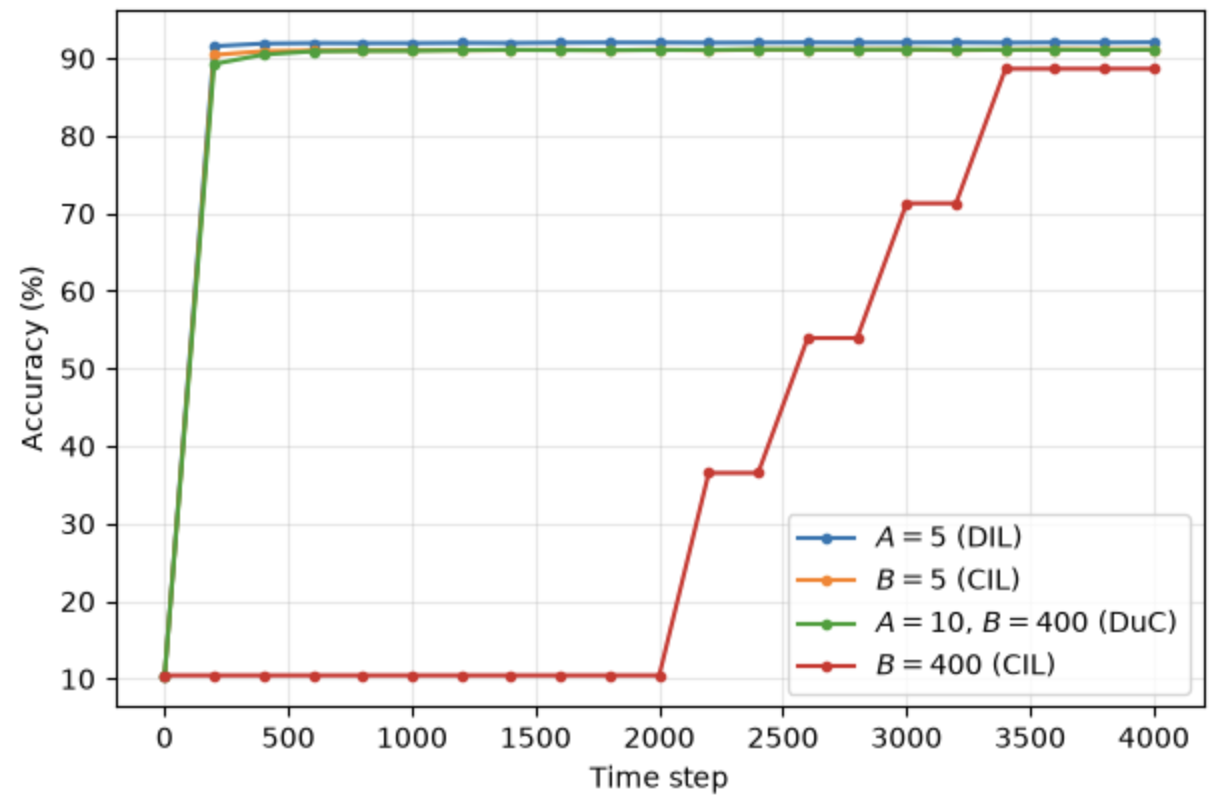}
\caption*{(a)}
\end{minipage}
\hfill
\begin{minipage}[b]{0.45\linewidth}
\centering
\includegraphics[width=\linewidth]{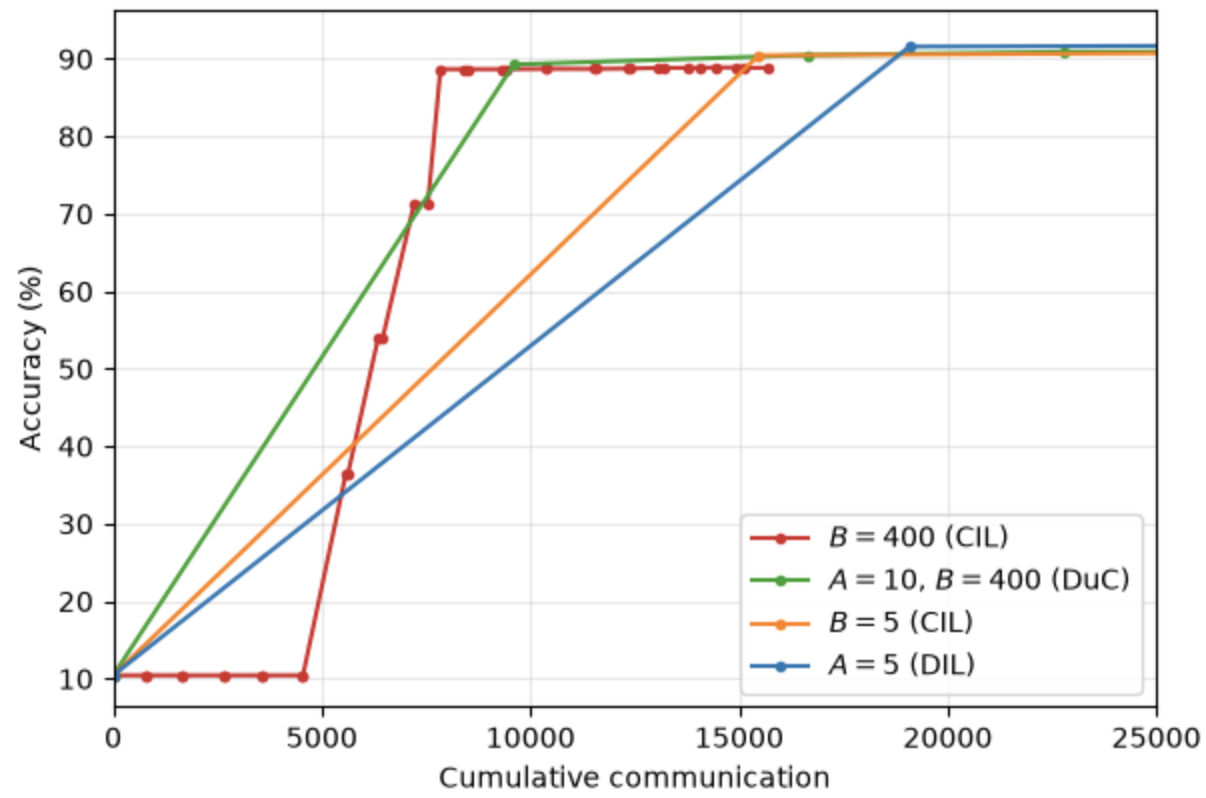}
\caption*{(b)}
\end{minipage}
\caption{MNIST classification on the complete graph. Classification accuracy is plotted against (a) elapsed time steps and (b) cumulative communication for \textsc{DIL} with $A = 5$, \textsc{CIL} with $B = 5$ or $B = 400$, and \textsc{DuC} with $(A, B) = (10, 400)$. In (a), \textsc{DuC} approaches its accuracy plateau within the first few hundred time steps, on a similar timescale to \textsc{DIL} with $A = 5$ and \textsc{CIL} with $B = 5$. With $B = 400$, \textsc{CIL} remains near chance accuracy for about $2000$ time steps and improves in stages as new walks are created after temporary extinction. In (b), \textsc{CIL} with $B=400$ uses the least cumulative communication to reach a high accuracy, followed by \textsc{DuC}. \textsc{DIL} with $A = 5$ and \textsc{CIL} with $B = 5$ require substantially more communication to reach the same accuracy.}
\label{fig:mnist_com}
\end{figure}

Fig.~\ref{fig:mnist_com}(a) plots MNIST classification accuracy against time steps on the complete graph. \textsc{DuC} with $(A, B) = (10, 400)$ approaches its accuracy plateau within the first few hundred time steps, nearly as quickly as \textsc{DIL} with $A=5$ and \textsc{CIL} with $B=5$. \textsc{CIL} with $B=400$ stays near chance accuracy for about $2000$ time steps and reaches its plateau only around step $3400$. As in the linear regression experiments, its stepwise progress reflects periods of temporary RW extinction, when training pauses until new walks are created.

Fig.~\ref{fig:mnist_com}(b) plots accuracy against cumulative communication. At a high target accuracy, \textsc{CIL} with $B=400$ uses the least communication, followed by \textsc{DuC}. \textsc{DIL} with $A=5$ and \textsc{CIL} with $B = 5$ both use substantially more. \textsc{DuC} approaches its accuracy plateau in roughly as many rounds as the two small-threshold settings, while using less communication at comparable accuracy.

\begin{figure}[htbp]
\centering
\begin{minipage}[b]{0.45\linewidth}
\centering
MSE vs. time steps\par
\vspace{2mm}
\includegraphics[width=\linewidth]{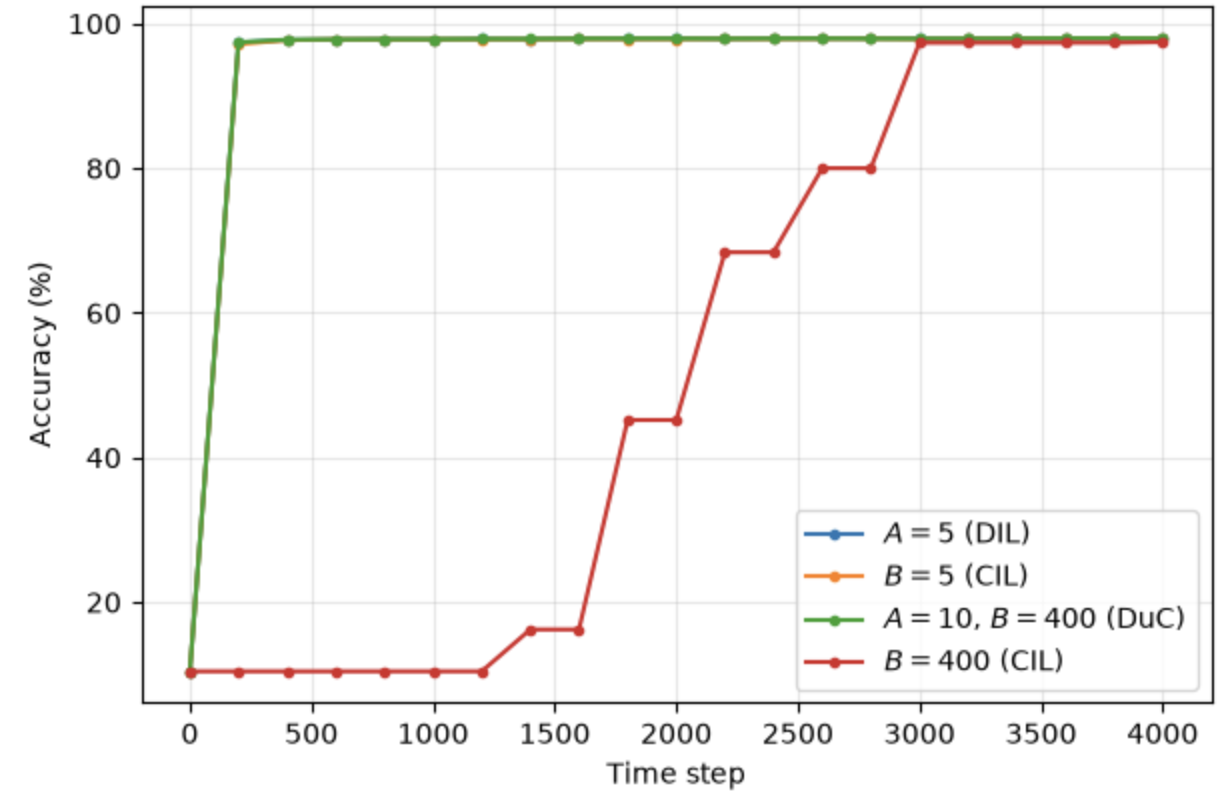}
\caption*{(a) Random regular graph}
\end{minipage}
\hfill
\begin{minipage}[b]{0.45\linewidth}
\centering
MSE vs. communication\par
\vspace{2mm}
\includegraphics[width=\linewidth]{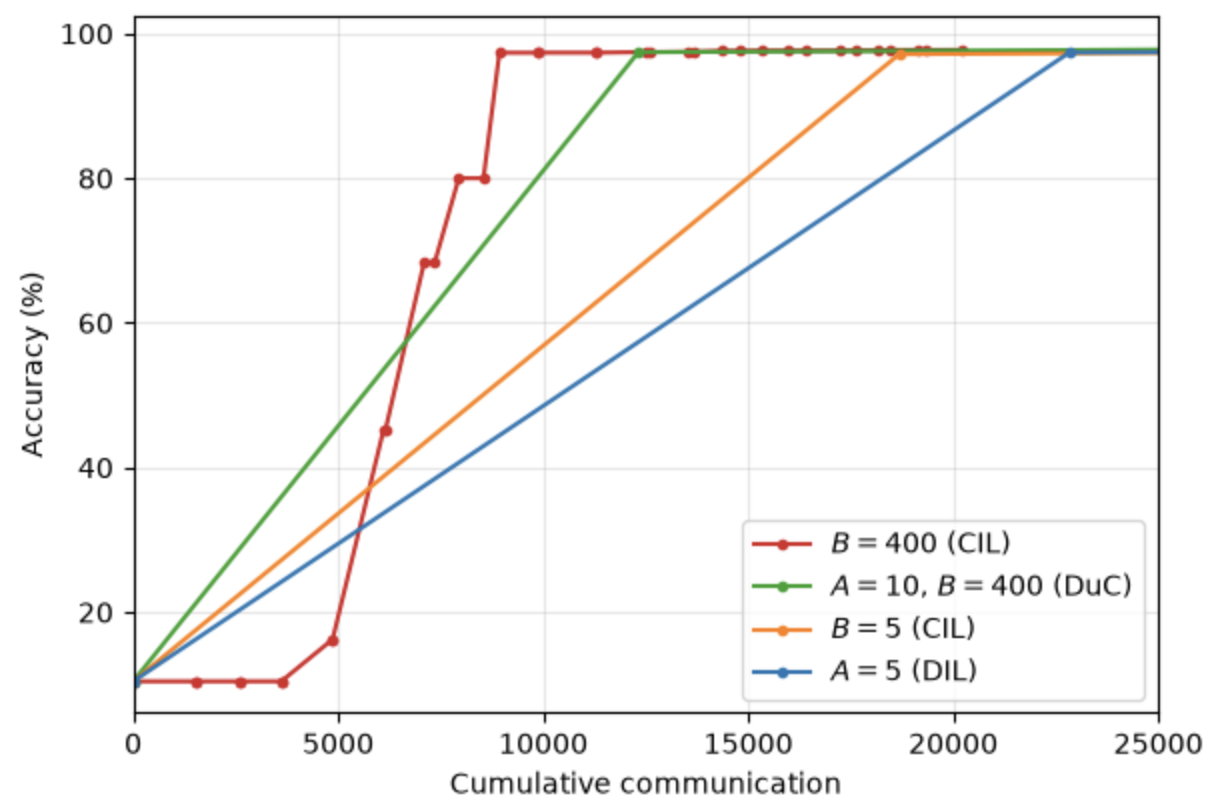}
\caption*{(b) Random regular graph}
\end{minipage}

\begin{minipage}[b]{0.45\linewidth}
\centering
\includegraphics[width=\linewidth]{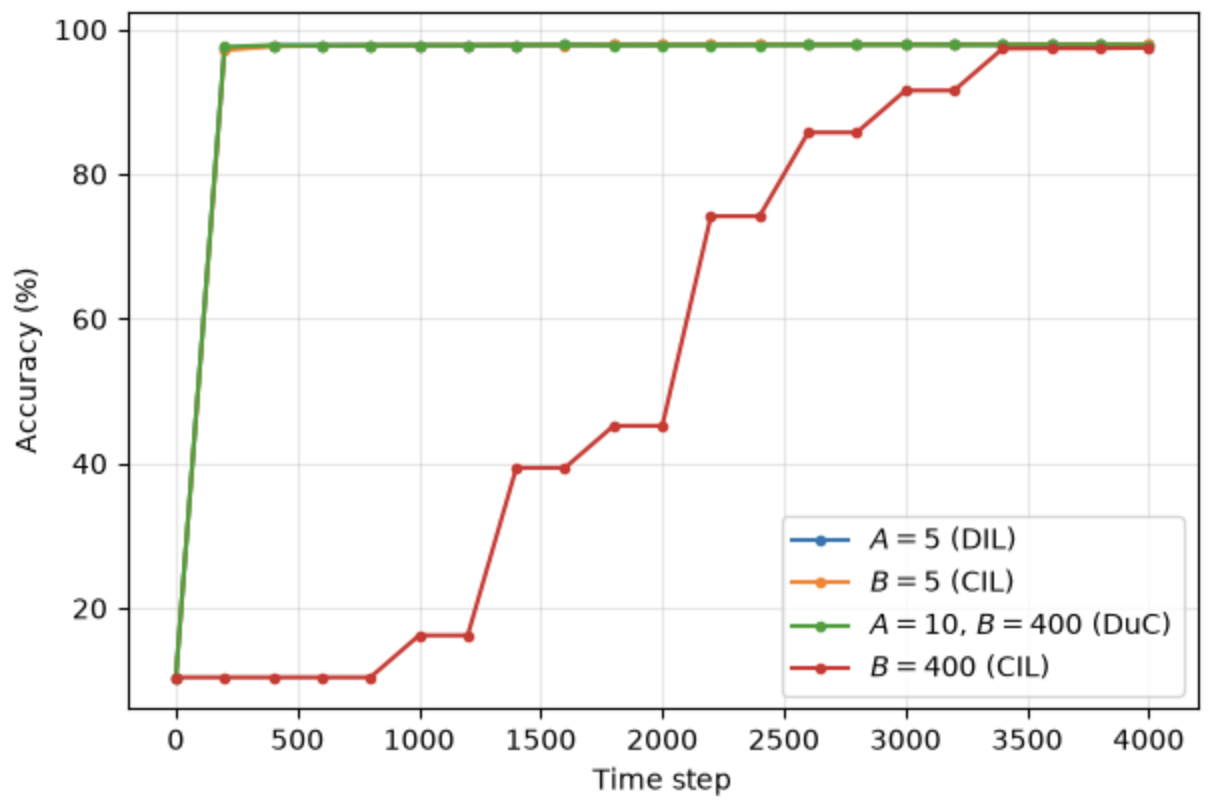}
\caption*{(c) Torus graph}
\end{minipage}
\hfill
\begin{minipage}[b]{0.45\linewidth}
\centering
\includegraphics[width=\linewidth]{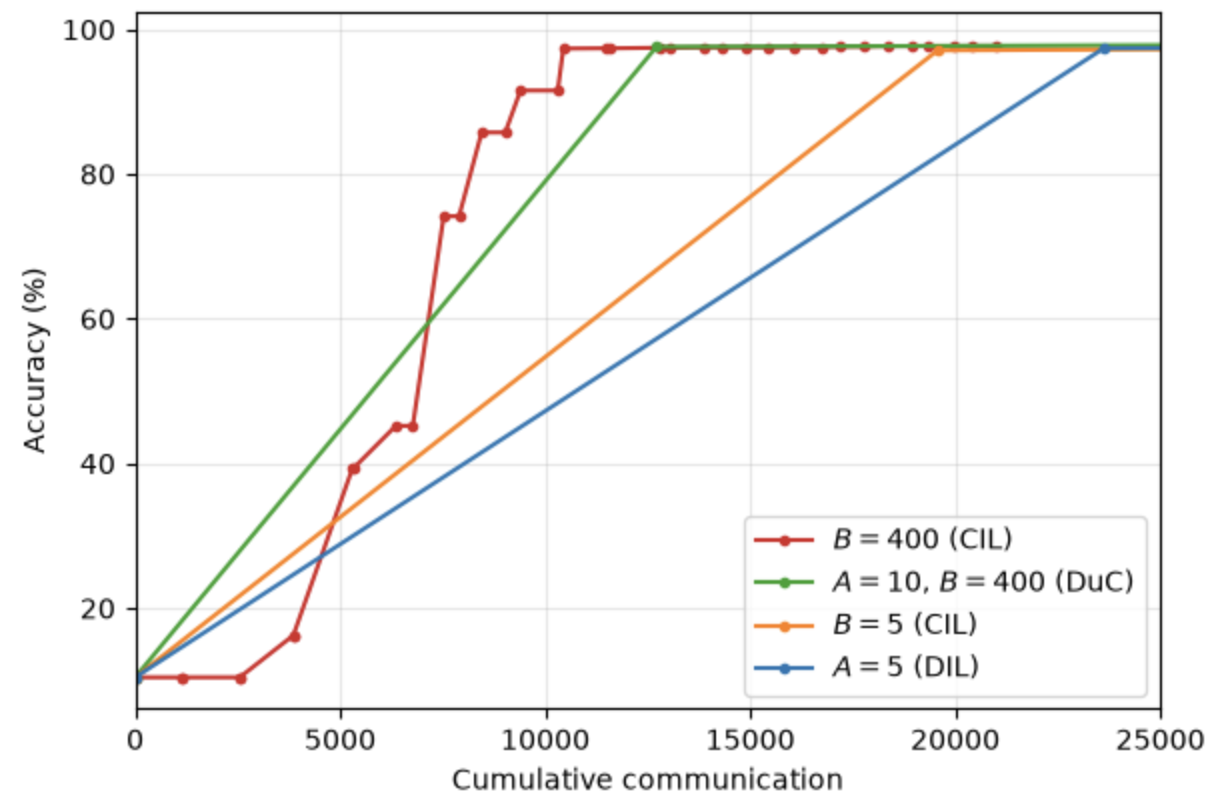}
\caption*{(d) Torus graph}
\end{minipage}

\begin{minipage}[b]{0.45\linewidth}
\centering
\includegraphics[width=\linewidth]{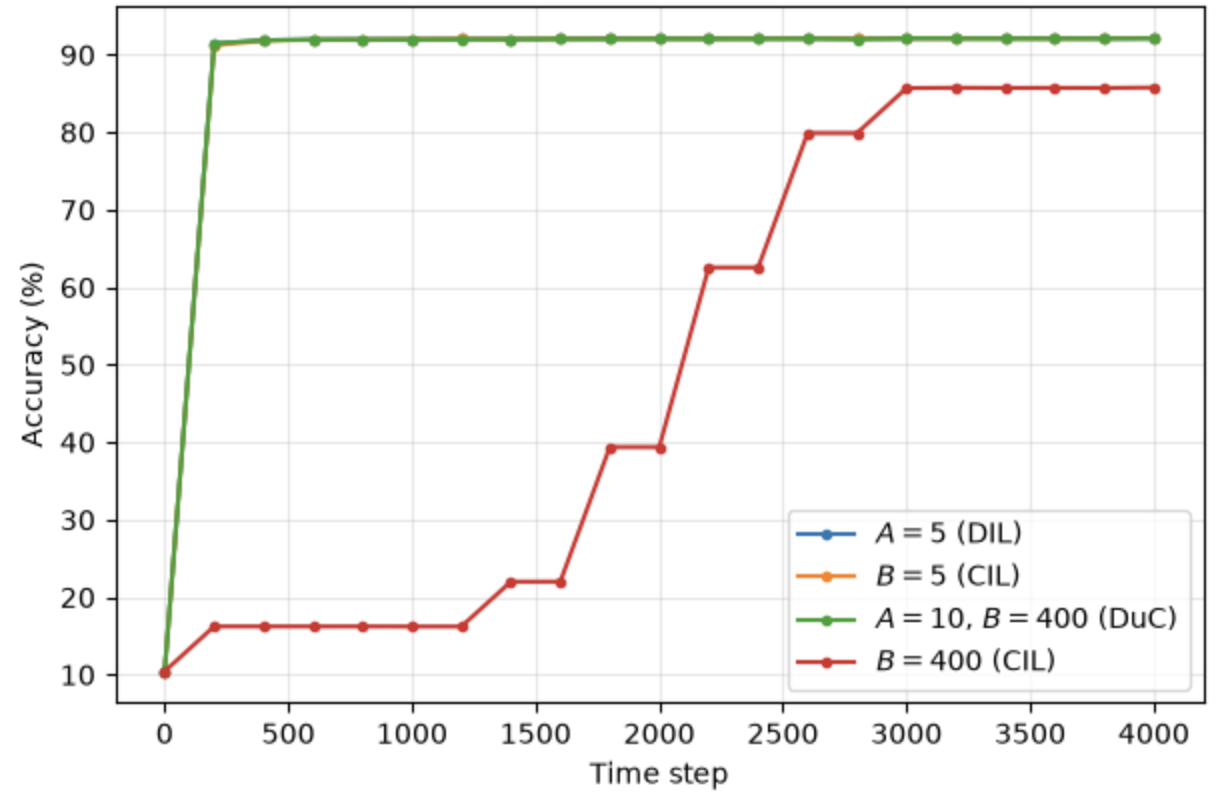}
\caption*{(e) Erd\H{o}s--R\'enyi graph}
\end{minipage}
\hfill
\begin{minipage}[b]{0.45\linewidth}
\centering
\includegraphics[width=\linewidth]{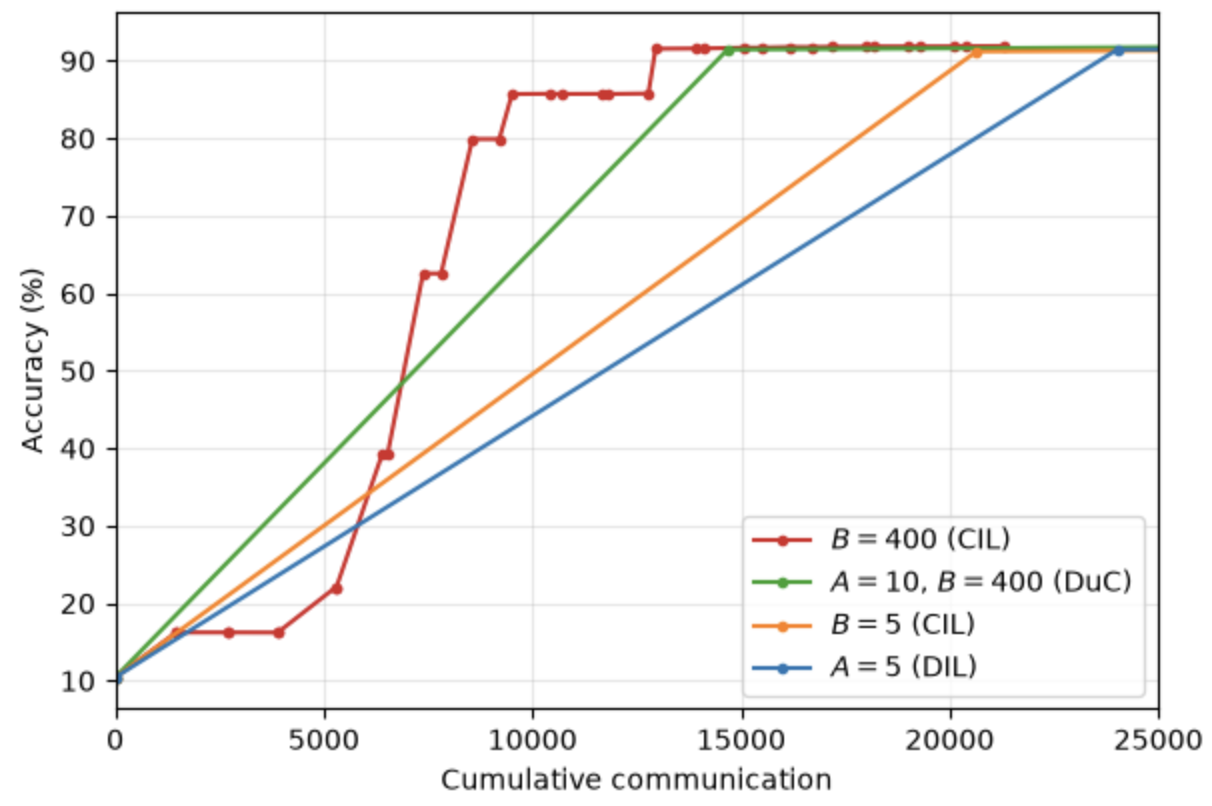}
\caption*{(f) Erd\H{o}s--R\'enyi graph}
\end{minipage}
\caption{(a), (c), (e): MSE v.s time steps for MNIST classification on random regular, torus, and Erd\H{o}s--R\'enyi graph graphs, respectively. (b), (d), (f): MSE v.s communication overhead for MNIST classification on random regular, torus, and Erd\H{o}s--R\'enyi graph graphs, respectively.}
\label{fig:mnist}
\end{figure}

The same trade-off appears on the random regular, torus, and Erd\H{o}s--R\'enyi graphs, as illustrated in Fig.~\ref{fig:mnist}.

\section{Conclusion}
This work provides an empirical proof of concept for \textsc{DuC}’s design principle: using \textsc{DIL} as the primary mechanism to sustain learning and \textsc{CIL} as a backup to recover from extinction. Across three learning tasks, \textsc{DuC} achieves comparable learning speed to \textsc{DIL} and \textsc{CIL}  while using less cumulative communication. Future work includes (i) jointly optimizing the duplication and creation thresholds under a communication budget and (ii) characterizing the fundamental limits of the trade-off, such as the minimum communication required to maintain average staleness below a prescribed level.

\bibliographystyle{IEEEtran}
\bibliography{IEEEabrv,references}

\clearpage
\appendices

\section{Existing Mechanisms}\label{App:ExistMecha}
The \textsc{Duplicate-If-Late} (DIL) rule, originally introduced as \textsc{Average Crossing} (AC) in \cite{AC}, is outlined in Algorithm~\ref{alg:AC}.

The core idea is as follows: each benign node $u \in \cB$ maintains a variable $L^{(u)}_t$, representing the most recent time \emph{prior to time $t$} at which node $u$ was visited by any RW.  If node $u$ has not been visited for too long, i.e., the interval $t-L_t^{(u)}$ exceeds a predetermined threshold $A_u$, node~$u$ suspects that at least one RW may have been lost. Then, with probability $q$, it duplicates a new RW as an {\it identical} copy of the currently visiting one (see lines~$5$-$6$ in Algorithm~\ref{alg:AC}). If multiple RWs arrive at node~$u$ at time~$t$ and the same condition met, node~$u$ selects one of the arriving RWs uniformly at random and duplicates it with probability $q$.

\begin{algorithm}[H]
\caption{Duplicate-If-Late (DIL) Algorithm}\label{alg:AC}
\begin{algorithmic}[1]
\State {\bf Input}: The graph $\mathcal{G}$, the thresholds $\{A_u\}_{u\in[N]}$, the initial recording $L_0^{(u)}=0$ for $u\in[N]$, the forking probability $q$, and the initial location of RWs $\cZ_0$.
\For{$t\ge 0$}
\For{$u\in\cB$}
\If{$u\in\cup_{j\in\cZ_t}X_{t, j}$}. 
\If{$u\in[N]$ and $t - L_t^{(u)} > A_u$}
\State With probability $q$, node~$u$ forks a new RW by uniformly copying one of the currently visiting RWs.
\EndIf
\State $L_t^{(u)}\leftarrow t$.
\EndIf
\EndFor
\EndFor
\end{algorithmic}
\end{algorithm}

We outline the \textsc{Create-If-Late} (CIL) algorithm in Algorithm~\ref{alg:LC} \cite{chen2026selfcreating}. The core idea is that each benign node creates a new RW if it has not been visited for too long.  In particular, each benign node $u \in \cB$ maintains a variable $L^{(u)}_t$, which records the last time \emph{before $t$} that node $u$ was visited by any RW. Using this timestamp, node $u$ computes the elapsed time since its most recent visit as $t - L^{(u)}_t$.  
If this interval exceeds a predetermined threshold $B_u$, node $u$ infers that some RW may have been lost, and with probability $q$, creates an \textit{identical} copy of the most recently visited RW stored in its local cache (lines~9, 10, 11 in Algorithm~\ref{alg:LC}). The newly created RW is then propagated independently according to the transition matrix $P$. If multiple RWs arrive at node $u$ simultaneously, the node retains any one of them at random.

\begin{algorithm}[H]
\caption{Create-If-Late (CIL) Algorithm}\label{alg:LC}
\begin{algorithmic}[1]
\State {\bf Input}: The graph $\mathcal{G}$, the thresholds $\set{B_u}_{u\in\cB}$, the initial recording $L_0^{(u)}=0$ for $u\in\cB$, the creation probability $q$, and the initial location of RWs $\cZ_0$.
\For{$t\ge 0$}
\For{$u\in\cB$}
\If{$u\in\cup_{j\in\cZ_t}X_j(t)$} 
\State $L_t^{(u)}\gets t$.
\Else
\If{$t - L_t^{(u)} \le B_u$}
\State $L_t^{(u)}\gets L_{t}^{(u)}$.
\Else
\State With probability $q$, node $u$ generates a new RW by replicating the RW that last visited it at time $L_t^{(u)}$.
\State If a new RW is created, $L_t^{(u)}\gets t$; otherwise $L_t^{(u)}\gets L_{t}^{(u)}$.
\EndIf
\EndIf
\EndFor
\EndFor
\end{algorithmic}
\end{algorithm}

\end{document}